%% file: main.tex
\pdfoutput=1
\documentclass{article}
\PassOptionsToPackage{dvipsnames,table}{xcolor}
\usepackage{iclr2027_conference,times}

\usepackage{xcolor}
\input{defs}
\title{\raggedright DMap: Efficient Dense Matching and Bundle Adjustment for Accurate 3D Reconstruction}
\author{%
Xudong Jiang$^{1}$, Philipp Lindenberger$^{1}$, Paul-Edouard Sarlin$^{2}$, Silvano Galliani$^{3}$, \\
\textbf{Christoph Vogel$^{3}$, Sunghwan Hong$^{1}$, Marc Pollefeys$^{1,3}$} \\
$^{1}$ETH Zurich \quad $^{2}$Google \quad $^{3}$Microsoft Spatial AI Lab
}
\iclrfinalcopy
\begin{document}
\raggedbottom
\maketitle
\input{fig/teaser}  %
\input{sec/abstract}
\input{sec/introduction}

\input{sec/related}

\input{sec/method}
\input{sec/experiments}

\input{sec/conclusion}

\clearpage
\input{sec/statements}

\bibliography{references}
\bibliographystyle{iclr2027_conference}
\clearpage
\appendix
\section*{Appendix}
\input{sec/appendix_tap}  %
\input{sec/appendix_uncertainty}
\input{sec/appendix_fusion}  %
\input{sec/appendix_dense}  %
\input{sec/appendix_ablation}  %
\input{sec/appendix_context}  %
\input{sec/appendix_gpuba}  %
\input{sec/appendix_depth}  %
\input{sec/appendix_fastmap}  %
\input{sec/appendix_scaling}  %
\input{sec/appendix_config}  %
\end{document}

%% file: defs.tex
\input{math_commands.tex}

\PassOptionsToPackage{nameinlink}{cleveref}
\usepackage[dvipsnames,table]{xcolor}
\definecolor{cvprblue}{rgb}{0.21,0.49,0.74}
\definecolor{darkred}{rgb}{0.70,0.13,0.13}
\usepackage{hyperref}
\hypersetup{
    breaklinks=true,
    colorlinks=true,
    citecolor=cvprblue,
    linkcolor=darkred,
    urlcolor=cvprblue
}

\usepackage[T1]{fontenc}
\usepackage[nopatch=eqnum]{microtype}
\usepackage{graphicx,booktabs,multirow,tabularx}
\usepackage{wrapfig}
\usepackage{tikz}
\usetikzlibrary{arrows.meta,positioning,fit,backgrounds}
\usepackage{colortbl}
\usepackage[capitalize,noabbrev]{cleveref}
\usepackage{placeins}

\newcommand{\method}{DMap}
\newcommand{\vggto}{VGGT-$\Omega$}
\newcommand{\romao}{RoMa-$\Omega$}
\newcommand{\romav}{RoMa~v2}
\newcommand{\blast}{BLASt3R}

\newcommand{\missing}{\textemdash}

\renewcommand{\*}[1]{\bm{\mathrm{#1}}}
\newcommand{\set}[1]{\{ #1 \}}
\newcommand{\norm}[1]{\left\lVert#1\right\rVert}

\newcommand{\numimages}{N}
\newcommand{\images}{\mathcal{I}}
\newcommand{\neighbors}{\mathcal{N}}

\newcommand{\pose}[2]{{}_{#1}\*T_{#2}}

\newcommand{\camera}{\*C}
\newcommand{\image}{\*I}
\newcommand{\depth}{\*D}
\newcommand{\pixelgrid}{\*P}

\newcommand{\warp}[2]{\*P_{#1\rightarrow#2}}
\newcommand{\confidence}[2]{\*W_{#1\rightarrow#2}}
\newcommand{\camproj}{\Pi}
\newcommand{\residual}{\*r}
\newcommand{\imagesize}[1]{H_{#1}{\times}W_{#1}}
\newcommand{\realR}{\mathbb{R}}

\definecolor{rankfirst}{HTML}{7CB696}
\definecolor{ranksecond}{HTML}{BEDBBD}
\definecolor{rankthird}{HTML}{E8F1E4}
\definecolor{groupgray}{HTML}{EEEEEE}
\newcommand{\fst}{\cellcolor{rankfirst}\bfseries}
\newcommand{\snd}{\cellcolor{ranksecond}}
\newcommand{\trd}{\cellcolor{rankthird}}

%% file: math_commands.tex
\usepackage{amsmath,amsfonts,bm}

\def\eqref#1{equation~\ref{#1}}

\def\1{\bm{1}}

\DeclareMathAlphabet{\mathsfit}{\encodingdefault}{\sfdefault}{m}{sl}
\SetMathAlphabet{\mathsfit}{bold}{\encodingdefault}{\sfdefault}{bx}{n}

%% file: fig/teaser.tex
\input{fig/teaser_numbers}
\begin{figure}[h!]
\centering
\resizebox{\linewidth}{!}{%
    \includegraphics[height=1.9in]{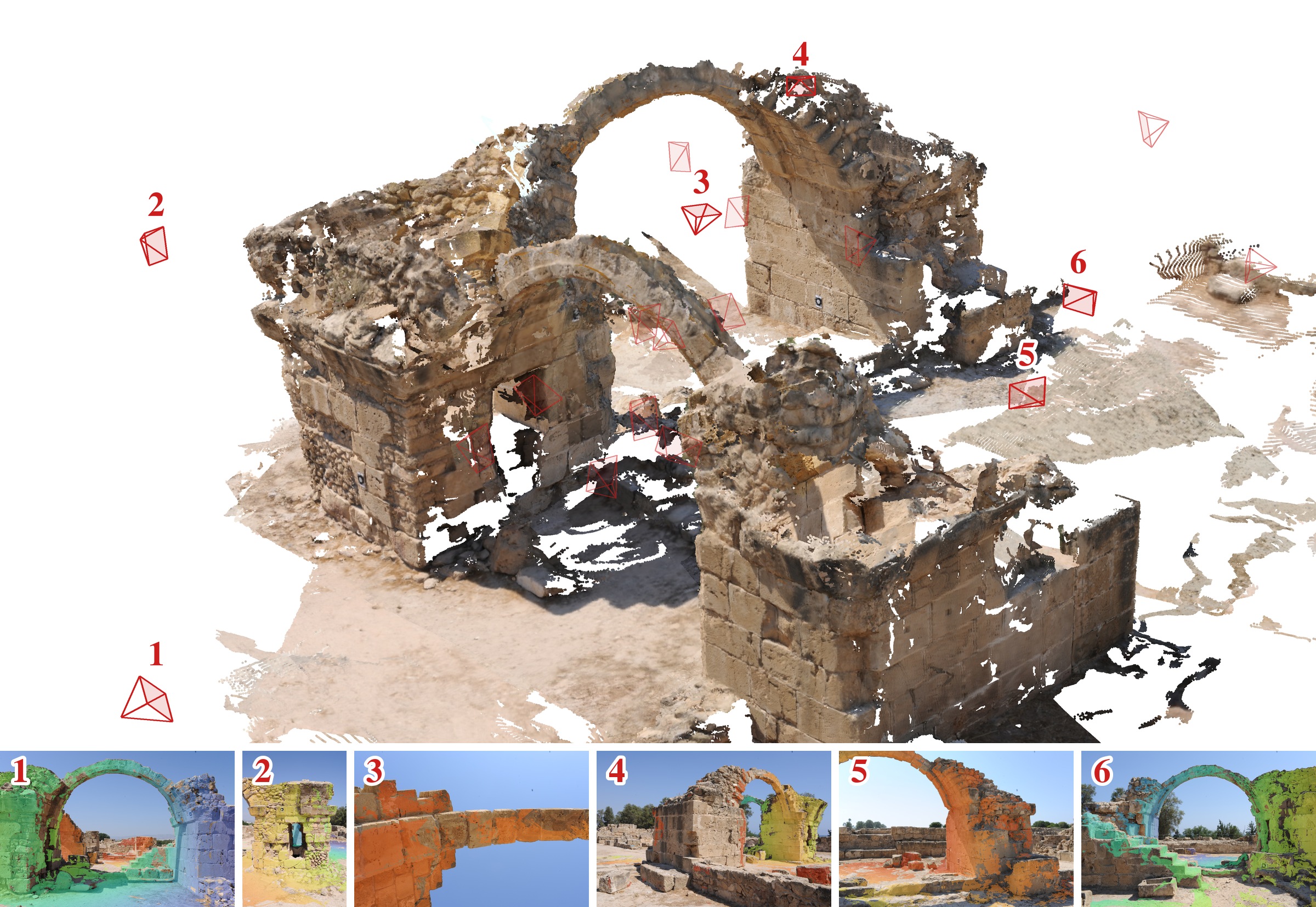}\hfill
    \includegraphics[height=1.9in]{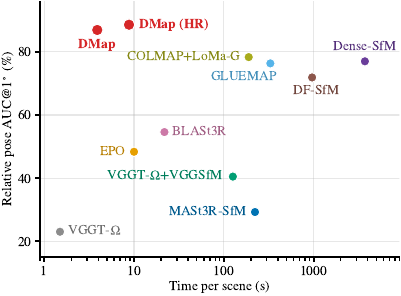}
}
\caption{\textbf{Accurate and fast dense bundle adjustment.}
(Left) Dense points and cameras (red) that \method{} reconstructs on the IMC~2023~\citep{imwchallenge2023} \texttt{cyprus} scene.
(Right) Relative-pose AUC at 1$^\circ$ against average time on the 25 ETH3D scenes.
\method{}~(HR) reaches \tsrOursAucOne\,\% in \tsrOursTime\,s per scene.
}
\label{fig:teaser}
\end{figure}

%% file: fig/teaser_numbers.tex
\newcommand{\tsrOursAucOne}{88.6}
\newcommand{\tsrOursTime}{8.8}
\newcommand{\tsrFastTime}{3.9}
\newcommand{\tsrBestOneName}{COLMAP + LoMa-G}
\newcommand{\tsrBestOneGap}{10.3}
\newcommand{\tsrBestOneSlower}{22}

%% file: sec/abstract.tex
\begin{abstract}
Deep 3D models provide remarkable global robustness, but direct regression acts as an information bottleneck that discards sub-pixel geometric constraints. Conversely, classical optimization achieves sub-pixel precision but fails to scale to dense correspondences and relies on heuristic, discrete track building. We present \method{}, a framework that bridges frozen foundation representations with efficient dense optimization. First, \method{} extracts dense multi-view correspondences from the latent features of a frozen multi-view backbone, amortizing per-view representation computation so that per-pair decoding reduces to lightweight coarse feature matching and local convolutional refinement. Second, we resolve the efficiency bottleneck of dense bundle adjustment by exploiting a regular view graph over regular 2D pixel grids rather than irregular point tracks. By anchoring tracks to source rays, dense warps enter the optimization directly without keypoint quantization or track merging, and millions of depth variables are marginalized in parallel within milliseconds. \method{} achieves state-of-the-art accuracy across unordered (ETH3D, Texture-Poor) and sequential (TUM RGB-D, ETH3D-SLAM) benchmarks, improving relative-pose AUC@$1^\circ$ to 88.6\% on ETH3D. Code will be available at \url{https://github.com/cvg/dmap}.

\end{abstract}

%% file: sec/introduction.tex
\section{Introduction}
\label{sec:intro}
3D reconstruction from unposed images requires jointly estimating camera poses, intrinsic parameters, and scene geometry.
Learning-based 3D foundation models (3DFMs)~\citep{wang2025vggt,wang2026vggtomega,burzio2026dejaview,leroy2026blast3r} have recently emerged as a powerful paradigm, regressing this geometry in a single forward pass with remarkable robustness. 
Rather than having 3DFMs directly output a single point estimate, we decouple probabilistic modeling of measurement uncertainty (e.g., depth and correspondences) from finding a solution in the resulting global energy landscape.
For the latter, we introduce an efficient implementation of well-established optimization routines, freeing the data-driven network from local optimization so it only needs to define the negative log-likelihood and initialize this highly non-convex energy landscape.
Formulating an explicit probabilistic landscape decouples raw visual evidence from the inductive biases baked into training data, such as ideal global-shutter pinholes with centered principal points. 

Finding the most probable reconstruction within this landscape is the domain of Bundle Adjustment (BA), which solves the non-linear least-squares problem via gradient-based or approximate second-order descent.
In recent years, the community has increasingly favored purely feed-forward models under the belief that iterative optimization is inherently slow and unscalable, especially for dense observations. 
 Modern methods frequently bypass BA entirely or severely thin out visual evidence into sparse tracks~\citep{duisterhof2025mast3r} or edges~\citep{epo2026} just to keep optimization tractable. We show that, with modern hardware, even dense 
 BA does not need to be the bottleneck. 
 The previous 
 performance penalty arose from managing irregular sparse point tracks, not from the iterative optimization itself. Parameterizing geometry constraints in a regular view graph with regular pixel grids yields a predictable, coalesced memory layout. Fused GPU kernels evaluate reprojection residuals and marginalize millions of scene geometry variables via the Schur complement in parallel, forming the reduced camera system in a few milliseconds.

As a result, dense BA becomes computationally lightweight and the bottleneck shifts back to the matching step that populates the objective. 
Pairwise dense matchers~\citep{edstedt2024roma,edstedt2025roma,nordstrom2026romaomega} run a heavy cross-view backbone for every image pair, coupling scene representation and match decoding. 
While pairwise correspondence output inevitably scales with the number of edges, extracting the scene representation need not: the feed-forward model that initialises the poses has already processed the entire view set and encoded a rich multi-view context into its latent representation. 
We amortize this expensive representation step by adapting per-image features from the shared backbone only once, regardless of the number of pairs to decode. The per-edge decoding then reduces to a lightweight operation: a coarse descriptor matching followed by local convolutional refinement. By decoupling joint scene representation from per-edge match decoding, dense multi-view matching scales efficiently even across dense view graphs.

This division of labour mirrors the scale hierarchy of the problem: as we move from high-level understanding to low-level alignment, the required receptive field collapses from a global to a local context. At the highest level, resolving view overlaps and coarse layouts requires a global receptive field, where attention excels. The coarse decoder then narrows the candidates to local patches. Next, the convolutional refiner further utilizes high-frequency local evidence from the image to pinpoint the sub-pixel location. Once this multi-scale visual evidence defines the energy landscape, BA acts on the search side. This principle reflects a broader paradigm shift across modern foundation models: while a language model can be scaled to approximate multi-digit arithmetic, querying a simple calculator remains exponentially cheaper while mathematically exact. 
Instead of scaling 3DFMs to accurately solve the non-linear optimization, they can be used to provide coarse global initialization that places the system in the correct basin of convergence, while local approximate second-order optimization 
descends the reprojection residuals to accurately converge to a local minimum.
Simply providing the right computational tools allows the model to operate at the scale of abstraction it is naturally suited for.

The result is a complete pipeline with feed-forward initialisation, multiview match decoding, and dense bundle adjustment where geometric refinement is both fast and accurate.
Using explicit reprojection residuals instead of implicit network weights allows the pipeline to naturally handle uncertainty and account for lens distortion and rolling shutter directly without retraining.

We make three contributions:
\begin{enumerate}
  \item \textbf{A lightweight multi-view match decoder.}
  A hierarchical decoder with a looped transformer adapter that extracts dense correspondences from a frozen multi-view backbone, sharing per-view computation across all edges. The marginal cost per pair reduces to a lightweight coarse feature matching and convolutional refinement.
    The head leverages multi-view context to resolve low-overlap pairs and the architecture is applicable across backbones.

  \item \textbf{Efficient dense bundle adjustment.}
We perform dense bundle adjustment over regular pixel grids rather than irregular point tracks which enables fused GPU kernels that construct and reduce the normal equations via the Schur complement in parallel. 
 The solver self-calibrates focal lengths, principal points, and radial distortion under a robust Cauchy loss.

  \item \textbf{A validated paradigm for tool-augmented 3D foundation models.} We combine foundation multi-view model features with explicit non-linear optimization into a complete, efficient pipeline for 3D reconstruction. Across extensive benchmarks, we demonstrate that delegating local optimization to numerical solvers enables learned feedforward models to achieve accurate 3D reconstruction while remaining robust and efficient.

\end{enumerate}

%% file: sec/related.tex
\section{Related Work}
\label{sec:related}

\paragraph{Feed-forward reconstruction.}
Feed-forward models regress geometry directly from images.
DUSt3R~\citep{wang2024dust3r} predicts pointmaps for an image pair and aligns the pairs globally, and MASt3R~\citep{leroy2024grounding} adds a matching head.
Later models reconstruct many views at once, with memory~\citep{spann3r,cut3r,must3r} or with global attention~\citep{yang2025fast3r,wang2025vggt,wang2026pi3,keetha2026mapanything,wang2026vggtomega}.
D\'ej\`a View (DVLT)~\citep{burzio2026dejaview} loops a shared transformer block to trade compute for accuracy at test time.
These models are robust to wide baselines and weak texture, but their predictions can lack geometric precision.
VGGT~\citep{wang2025vggt} achieves higher accuracy with bundle adjustment (BA), but the complete method takes substantially longer than feed-forward inference alone.
\method{} addresses this trade-off, improving geometric precision without compromising efficiency.

\paragraph{Reconstruction with learned geometric priors.}
BA can improve geometric precision, but limited multiview overlap or parallax can leave the reconstruction weakly constrained. Learned geometric priors provide additional constraints in these cases. MP-SfM~\citep{pataki2025mp} adds monocular depth and normal priors to incremental SfM.
VidMap~\citep{pataki2026vidmap} incorporates metric depth priors into global positioning and BA.
MASt3R-SfM~\citep{duisterhof2025mast3r} globally aligns the pairwise geometry predictions of MASt3R with sparse correspondences.
SLAM methods align feed-forward predictions through pose-graph optimization~\citep{mast3rslam,vggtslam,vggtlong}.
GLUEMAP~\citep{pan2026gluemap} runs a feed-forward model on local subgraphs of a large image set and turns its depth maps into virtual tracks to complement classical matching in global SfM.
EPO~\citep{epo2026} refines camera parameters and depths predicted by feed-forward models through cross-view edge alignment.
GGPT~\citep{chen2026ggpt} initializes sparse BA from feed-forward geometry, using sparse tracks sampled from pairwise dense matches. 
\blast{}~\citep{leroy2026blast3r} couples learned multiview matching with depth-regularized BA, jointly refining cameras, sparse 3D tracks, and coefficients of a learned log-depth basis. \method{} instead reuses the features of the feed-forward model for matching and uses dense matches in BA. Its formulation supports depth priors from the feed-forward model to regularize geometry.

\paragraph{Dense bundle adjustment.}
Classical SfM chains sparse keypoint matches into tracks and refines cameras and points by BA~\citep{triggs1999bundle,schonberger2016structure,pan2024glomap}.
FastMap~\citep{li2026fastmap} is a GPU global SfM method that replaces BA with first-order epipolar adjustment.
The Schur complement eliminates the points that couple only to the cameras that observe them~\citep{triggs1999bundle,agarwal2010bundle}, while multicore and GPU solvers parallelize the reduced camera system~\citep{wu2011multicore,ren2022megba}.
BAE~\citep{zhan2026bae} integrates GPU BA with PyTorch and PyPose~\citep{wang2023pypose}.
Sparse keypoints, however, can suffer from localisation noise and poor repeatability across views.
Later works refine keypoints and tracks with dense features~\citep{dusmanu2020mvopt,lindenberger2021pixsfm} or replace the detector by semi-dense and dense matchers~\citep{he2024dfsfm,lee2025densesfm,lee2026mvroma}, but still merge the matches into sparse, irregular tracks.
Photometric methods optimise dense structure directly~\citep{newcombe2011dtam,delaunoy2014photometric}, and LSPBA~\citep{woodford2020lspba} anchors each landmark on the ray of a source pixel and refines millions of them with hundreds of cameras.
For video, DROID-SLAM~\citep{teed2021droid} builds on learned dense BA~\citep{tang2019banet,teed2020deepv2d}. It solves for one inverse depth per pixel against dense flow and eliminates the diagonal depth block by the Schur complement.
DroidCalib~\citep{hagemann2023droidcalib} adds the camera intrinsics to this BA, including models with lens distortion, and MegaSaM~\citep{li2025megasam} and ViPE~\citep{vipe} later add monocular depth priors.
\method{} keeps the source-anchored depth parameterisation but applies it to unordered image sets as well as video, at higher resolution.
It self-calibrates a camera with radial distortion~\citep{fitzgibbon2001radial}, corrects rolling shutter~\citep{hedborg2012rolling}, and exploits the regular pixel grid for fused GPU kernels.

\paragraph{Dense matching.}
Dense matchers estimate a correspondence for every pixel.
DKM~\citep{edstedt2023dkm}, RoMa~\citep{edstedt2024roma} and \romav{}~\citep{edstedt2025roma} match globally at a coarse stride and refine with convolutional stages. UFM~\citep{zhang2025ufm} unifies wide-baseline matching with optical flow~\citep{teed2020raft}.
Their pair-dependent processing scales with the number of image pairs.
MV-RoMa~\citep{lee2026mvroma} extends RoMa to one source and several targets at once to build tracks.
Probing studies find correspondences inside the attention of feed-forward 3D models~\citep{bratulic2025geometric,zhang2026extremeview}.
\romao{}~\citep{nordstrom2026romaomega} replaces the frozen encoder of \romav{} with \vggto{} and confirms that these representations carry strong matching cues, but it still runs the trunk once per image pair.
\method{} decodes correspondences from the feed-forward model it already runs for initialisation.
A looped adapter~\citep{dehghani2019universal,burzio2026dejaview} runs once over all views, and the descriptor fields are computed once per view, so each pair costs only a descriptor comparison and a convolutional refinement.

%% file: sec/method.tex
\section{Method}
\label{sec:method}

\input{fig/overview}

\paragraph{Problem formulation.}
We consider $\numimages$ images, denoted by
$\set{\image_i\in\realR^{\imagesize{i}} \mid i\,{\in}\,\images\,{=}\,\set{1\dots\numimages}}$,
each with size $\imagesize{i}$.
We aim to estimate the pose $\pose{w}{i}\,{\in}\,\*{SE}(3)$ of each image, which transforms a 3D point from the camera to the world coordinate frame,
the intrinsic camera parameters $\camera_i$,
and a dense depth map $\depth_i\,{\in}\,\realR^{\imagesize{i}}$, whose scale is consistent with the poses.

\paragraph{Overview.}
A feed-forward model predicts all three quantities in one forward pass, providing a fast and robust initialisation~(\cref{sec:init}).
We extract dense correspondences from its frozen features with a lightweight multiview decoder~(\cref{sec:matching})
and refine the geometry with BA over the reprojection residuals and a depth prior from the feed-forward model~(\cref{sec:dba}).
We can further improve dense reconstruction by aggregating cross-view consensus weighted by uncertainty~(\cref{sec:fusion}).
The pipeline is summarised in \cref{fig:overview}.

\subsection{Robust initialisation}
\label{sec:init}

We use \vggto{}~\citep{wang2026vggtomega} by default, sharing its forward pass between initialisation and matching.
The backbone is frozen; only the matching decoder is trained~(\cref{sec:supp-train}).
Our approach generalises across feed-forward backbones, with consistent final accuracy~(\cref{tab:backbone}).

\subsection{Multiview match decoder}
\label{sec:matching}

For each pair $(i,j)$, the decoder estimates a dense correspondence map $\warp{i}{j}\in\realR^{\imagesize{i}\times2}$ with confidence $\confidence{i}{j}\in[0,1]^{\imagesize{i}}$, where $\warp{i}{j}^k$ is the 2D coordinate in image~$j$ of pixel~$k$ in image~$i$.
We denote by $\pixelgrid_i$ the coordinates of pixel centres in~$i$, so that $(\pixelgrid_i^k, \warp{i}{j}^k)$ forms a correspondence.
The target coordinate is not restricted to an integer value and is thus sub-pixel accurate.

\paragraph{Loop transformer.}
We adapt and extract the matching-relevant representation with a recurrent, weight-shared transformer~\citep{dehghani2019universal,burzio2026dejaview}.
The input is first linearly projected.
Then $K$ iterations alternate a within-view block and a cross-view attention block~\citep{wang2025vggt}, with the same weights at every iteration.
Learned per-channel gates, conditioned on the iteration coordinate via sinusoidal embeddings~\citep{vaswani2017attention}, scale each block's residual contribution.
At training time, $K$ is sampled per update from a Beta distribution ($K \in [3, 12]$), as in D\'ej\`a View~\citep{burzio2026dejaview}; at inference it is selectable within this range. %
All views share the adapter.
Within-view computation is reused across the pairs incident to each image; only the global attention scales quadratically with the number of views.

\input{fig/pair_cost}
\paragraph{Hierarchical decoding.}
We separate finding a corresponding region from locating the match precisely within it. Per-view convolutional heads produce unit-normalised 64-dimensional descriptors on a stride-4 grid, using pixel-shuffle upsampling~\citep{shi2016pixelshuffle} from the token resolution.
A second finer per-view head upsamples the features by $3{\times}$ to a finer grid, whose cell centres align with those of the coarser grid.
The global nearest neighbour centres a $13{\times}13$ window on this finer grid; a soft-argmax over descriptor similarities within the window yields sub-cell target coordinates.
Both descriptor fields are computed once per view and reused across all pairs from that view.
Pair-dependent work consists only of descriptor comparisons and coordinate averaging. Finally, a convolutional refiner with the \romav{} architecture~\citep{edstedt2025roma} refines the coarse warp.
Its resolution and number of passes can be set at runtime to trade speed for accuracy~(\cref{tab:eth3d}).

\paragraph{Efficiency.}
Everything computed per view (the frozen cross-view context, the adapter, the descriptor heads, the local field and the refiner features) is shared across all edges from that view.
Per-edge cost consists only of descriptor comparisons, coordinate decoding, and convolutional refinement.
The coarse decode alone typically costs under 1\,ms per edge; the refiner dominates, and its cost depends on the chosen resolution and strides~(\cref{fig:pair_cost}).

\subsection{Efficient dense bundle adjustment}
\label{sec:dba}

\paragraph{From dense correspondences to tracks.}
For each pixel $k$ in image~$i$, the matcher produces continuous target coordinates $\warp{i}{j}^k$ in each neighbouring view $j \in \neighbors_i$.
These observations share one depth variable anchored to the source ray, forming a star-shaped track without keypoint detection or global track merging, as in LSPBA and DROID-SLAM~\citep{woodford2020lspba,teed2021droid}.
The source location is exact by construction, and the target coordinates keep their continuous, sub-pixel values; no snapping or quantisation is needed.
Every pixel in a source image has the same set of target views, a regular computation pattern that parallelises efficiently on a GPU.

\paragraph{Cost function.}
Given an image pair $(i,j)$, the correspondence of each pixel $k$ in $i$ yields a reprojection residual
\begin{equation}
  \residual_{ijk}
  = \camproj\!\left(
    \pose{j}{i} \; \depth_i^k \;
    \camproj^{-1}\!\left(\pixelgrid_i^k, \camera_i\right),\,
    \camera_j
  \right) - \warp{i}{j}^k,
\end{equation}
where $\camproj$ projects a 3D point onto the image plane given intrinsic parameters, with inverse $\camproj^{-1}$, and $\pose{j}{i} = \pose{w}{j}^{-1}\pose{w}{i}$ is the relative pose between $i$ and~$j$.
The total cost is
\begin{equation}
  E = \sum_{i \in \images} \sum_{j \in \neighbors_i} \sum_{k \in \imagesize{i}}
  \confidence{i}{j}^k \, \rho\bigl(\norm{\residual_{ijk}}^2\bigr)
  + \sum_{i \in \images} \sum_{k \in \imagesize{i}}
  \omega_i^k \, \rho_{\mathrm{p}}\Bigl(\bigl(\log \depth_i^k - \log \hat\depth_i^k - s_i\bigr)^2\Bigr),
\end{equation}
where $\confidence{i}{j}^k \in [0,1]$ is the matching confidence, $\rho$ is a robust loss (Cauchy~\citep{triggs1999bundle}) that down-weights gross matching errors, and $\hat\depth_i$ is the feed-forward depth prediction.
The second term is a log-depth prior with its own Cauchy loss $\rho_{\mathrm{p}}$ that regularises weakly constrained rays, with weight $\omega_i^k = \lambda_{\mathrm{p}}\,\tilde{c}_i^k$ scaling a global strength~$\lambda_{\mathrm{p}}$ by the feed-forward model's per-pixel confidence.
Operating in log space with a per-image scale~$s_i$ supervises only relative depth and does not shrink the reconstruction.

\paragraph{Camera models.}
Beyond the pinhole model, we extend the BA to handle radial lens distortion~\citep{fitzgibbon2001radial,hagemann2023droidcalib} and rolling-shutter effects~\citep{hedborg2012rolling}.
For uncalibrated video, we optimise a shared camera with focal length, principal point, and a radial coefficient~$k_1$.
For rolling-shutter cameras, we correct the correspondence coordinates with a rotation-only model estimated from neighbouring poses.
The readout duration is selected by comparing BA merits across candidate values, including a global-shutter hypothesis.

\paragraph{Edge selection.}
Exhaustive matching over all image pairs is unnecessary.
For unordered image sets, frustum overlap from the initial cameras scores candidate pairs; per-source target views are sampled without replacement using Laplacian edge-leverage scores~\citep{spielman2011sparsification}, which favour less redundant connections, at a budget of 8--16 edges per source image.
For video sequences, uniformly spaced keyframes match against each other, while the remaining frames match against their nearest keyframes and temporal neighbours.

\paragraph{Optimisation.}
We solve this nonlinear least-squares problem with Levenberg--Marquardt~\citep{levenberg1944method,marquardt1963algorithm}.
Each depth $\depth_i^k$ is a scalar that couples only to the cameras observing pixel~$k$, so the depth block of the Gauss-Newton Hessian is diagonal and is eliminated by one division per pixel via the Schur complement~\citep{triggs1999bundle,teed2021droid}.
The reduced system has only about seven unknowns per image and is solved exactly by direct factorisation.

BA is often assumed to be the slow stage of reconstruction, yet ours takes less time than the matching that feeds it~(\cref{fig:video_cost}).
The reason is regularity: all pixels of a source image are observed in the same target views on the same grid, so the observations form fixed-shape tensors rather than tracks of varying length that require scattered memory access.
A fused kernel computes residuals and derivatives in one pass, and the Schur complement of all pixels of an image reduces to one batched matrix product.
We cap the optimisation at 20 iterations, by which the BA has usually converged.

\paragraph{Depth uncertainty.}
The diagonal depth block of the Gauss-Newton Hessian supplies a per-pixel uncertainty estimate at no additional cost:
\begin{equation}
  \Sigma_{\depth_i}^k {}^{-1} =
  \sum_{j \in \neighbors_i}
  \confidence{i}{j}^k
  \left(
  \frac{\partial \residual_{ijk}}{\partial \depth_i^k}^\top
  \frac{\partial \residual_{ijk}}{\partial \depth_i^k}
  \right).
  \label{eq:uncertainty-depth}
\end{equation}
This uncertainty is reduced with more views, a higher correspondence confidence, or better geometric constraints.

\subsection{Depth fusion}
\label{sec:fusion}

For dense reconstruction, a second optimization with the cameras fixed solves one depth for every refined pixel, and a lightweight fusion consolidates the resulting depth maps without new matching.
It first calibrates the uncertainty of \cref{eq:uncertainty-depth} with the residual noise that the BA measures at each pixel~(\cref{sec:supp-uncertainty}).
It then blends each depth with the scale-aligned feed-forward prior, so that weakly constrained pixels move towards the prior.
Finally, each pixel is projected into its neighbouring views.
A view supports the pixel if the two depths agree within three standard deviations.
The fused depth is the median of the most certain of these supporting depths, weighted by their inverse variances~(\cref{sec:supp-fusion}).

%% file: fig/overview.tex
\begin{figure}[t]
\centering
\includegraphics[width=\linewidth]{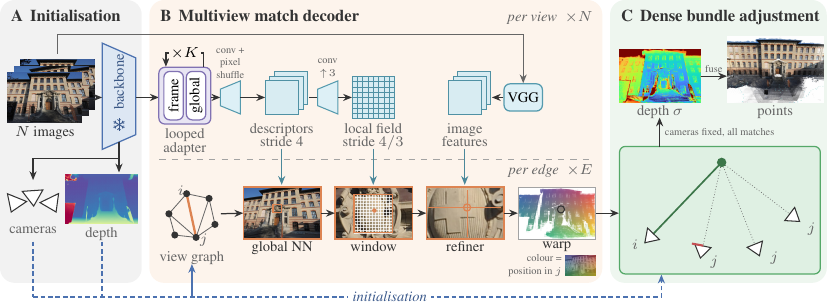}
\caption{\textbf{Pipeline overview.}
(A)~A frozen feed-forward network predicts the initial cameras and depths.
(B)~The upper lane runs once per view and is shared by all edges $i\to j$ (lower lane). The insets follow the circled source pixel; the warp is coloured by the matched position in~$j$, with the confidence as opacity.
(C)~Bundle adjustment refines cameras and depths, then the depths alone from all matches; their uncertainty~$\sigma$ guides fusion.
Examples from ETH3D \texttt{facade}.}
\label{fig:overview}
\end{figure}

%% file: fig/pair_cost.tex
\begin{wrapfigure}{R}{0.45\linewidth}
\centering
\includegraphics[width=\linewidth]{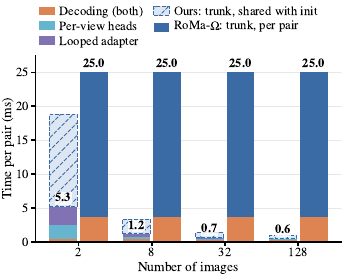}
\caption{\textbf{Per pair average coarse matching cost.}
Left ours, right \romao{}.
}
\label{fig:pair_cost}
\end{wrapfigure}

%% file: sec/experiments.tex
\input{tab/eth3d_pose}
\section{Experiments}
\label{sec:experiments}

\subsection{Pose estimation}
\label{sec:pose}

We evaluate pose estimation on four benchmarks: ETH3D~\citep{schops2017eth3d} (25 high-resolution unordered scenes, relative-pose AUC), Texture-Poor from DF-SfM~\citep{he2024dfsfm} (840 test bags, relative-pose AUC), TUM RGB-D \textit{fr1}~\citep{sturm2012tum} (9 indoor sequences, ATE RMSE, calibrated and uncalibrated), and ETH3D-SLAM~\citep{schops2019bad} (8 sequences, ATE RMSE).
We follow the \blast{}~\citep{leroy2026blast3r} protocol for the video benchmarks and self-calibrate with camera sharing unless ground-truth intrinsics are provided.
All timings are on one RTX 5090.
\Cref{tab:eth3d,tab:texturepoor,tab:tum,tab:eth3dslam} report the results, and \cref{sec:supp-config} lists the configuration of the main experiments.

\input{tab/texturepoor_pose}
\input{tab/tum_pose}
\input{tab/eth3d_slam_pose}

\input{tab/depth_pixel}  %

\input{fig/video_cost_breakdown}  %

\begin{figure}[t]
  \centering
  \begin{minipage}[t]{0.325\linewidth}
    \centering
    \includegraphics[width=\linewidth]{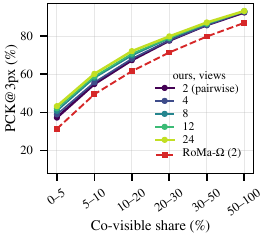}\\
    {\small (a) PCK@3px by overlap}
  \end{minipage}\hfill
  \begin{minipage}[t]{0.325\linewidth}
    \centering
    \includegraphics[width=\linewidth]{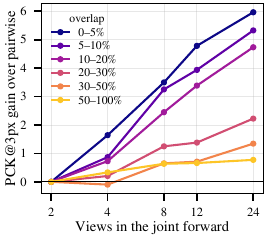}\\
    {\small (b) Gain vs.\ context views}
  \end{minipage}\hfill
  \begin{minipage}[t]{0.325\linewidth}
    \centering
    \includegraphics[width=\linewidth]{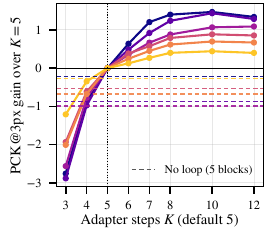}\\
    {\small (c) Gain vs.\ adapter steps $K$}
  \end{minipage}
  \caption{\textbf{Multiview context on MegaDepth-X~\citep{li2026longtail}.}
    Refined PCK@3px at $518^2$.
    (a,\,b)~Context views improve accuracy across all overlap bins, with the largest gains at low overlap.
    (c)~More adapter steps improve accuracy; a non-looped variant with five separate blocks (dashed) generalises worse.
    }
  \label{fig:mdx-context}
\end{figure}

\subsection{Dense depth}
\label{sec:depth-eval}

We evaluate per-pixel depth on the official ScanNet++~\citep{yeshwanth2023scannetpp} validation split (50 scenes) and on the 13 ETH3D scenes with ground-truth depth, both without known poses~(\cref{tab:supp-depth}).
BA improves upon the initial \vggto{} depth and makes its scale consistent across views, so per-scene scaling aligns it almost as well as per-image scaling.
Fusion~(\cref{sec:fusion}) further improves depth in both settings.
\Cref{sec:supp-depth} provides the full protocol and discussion, and \cref{sec:supp-dense} evaluates the dense point clouds against the ETH3D laser scans.

\subsection{Ablations}
\label{sec:ablations}

\input{tab/backbone_ablation}
\paragraph{Backbone ablation.}
Our decoder generalises across frozen feed-forward trunks.
We train the same head on Pi3X~\citep{wang2026pi3}
and DVLT~\citep{burzio2026dejaview} and run the same high-resolution refinement and dense BA.
From a common \vggto{} initialisation, all three reach nearly the same accuracy, within $0.2$ AUC@$1^\circ$~(\cref{tab:backbone}).
Each trunk can also supply its own initialisation: DVLT then matches \vggto{} ($88.54$ vs.\ $88.60$), so the whole pipeline runs on a single backbone.
Pi3X drops by $2.9$; one scene (\emph{exhibition\_hall}) explains most of it, where its predicted poses are essentially wrong and BA converges to a wrong minimum.
Dense BA makes the result accurate but relies on the feed-forward model for robustness: it does not recover a grossly wrong initial pose.

\begin{figure}[tb]
  \centering
  \includegraphics[width=\linewidth]{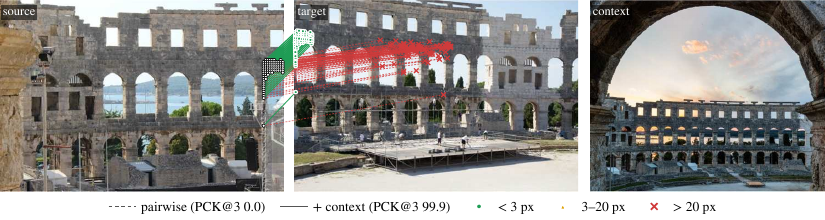}
  \caption{\textbf{One context image rescues a pair with low overlap and symmetry.}
    A MegaDepth-X pair with $1.7\%$ overlap: matched alone, ours scores $0.0$ PCK@3; with one bridging image that sees both, $99.9$.}
  \label{fig:supp-bridge}
\end{figure}

\paragraph{Multiview context on MegaDepth-X.}
MegaDepth-X~\citep{li2026longtail} samples difficult pairs from a long-tailed distribution of viewpoint changes; we evaluate on its 127 held-out test scenes~(\cref{fig:mdx-context}).
Context views improve accuracy in every overlap bin, most at low overlap.
\Cref{fig:supp-bridge} shows an example that pairwise matching misses and one context image recovers, and \cref{sec:supp-context} gives further examples.
Increasing the adapter from $K{=}5$ to $K{=}8$ steps adds $0.9$ PCK@3, and a non-looped variant with five separate blocks, trained identically, generalises worse, which supports weight sharing.

\subsection{Runtime analysis}
\label{sec:runtime}

\Cref{fig:video_cost} breaks down the per-video cost on ETH3D-SLAM: dense BA is the cheapest stage, and matching costs about as much as the feed-forward pass.
\Cref{tab:supp-gpuba} compares our BA against existing GPU BA solvers on the same dense matches.
It is 3.0$\times$ faster than DROID-SLAM's BA on ETH3D and 8.6$\times$ faster on TUM, and at least 15$\times$ faster than DroidCalib and the general-purpose solvers MegBA and BAE, while using less memory~(\cref{sec:supp-gpuba}).
\Cref{sec:supp-fastmap} compares \method{} with FastMap on scenes with several thousand images, and \cref{sec:supp-scaling} measures how BA runtime and memory scale with the number of views.
\input{tab/gpuba}

%% file: tab/eth3d_pose.tex
\begin{table}[t]
\caption{\textbf{ETH3D pose estimation}~\citep{schops2017eth3d}.
Relative-pose AUC (\%) at 1/3/5/30$^\circ$ and mean seconds per scene.
On these high-resolution scenes, upsampling and re-refining improves accuracy at the cost of speed.
}
\label{tab:eth3d}
\centering\small
\setlength{\tabcolsep}{4.5pt}
\resizebox{\linewidth}{!}{
\begin{tabular}{@{}lrrrrr@{}}
\toprule
Method & @1$^\circ$ & @3$^\circ$ & @5$^\circ$ & @30$^\circ$ & Time (s) \\
\midrule
MASt3R-SfM~\citep{duisterhof2025mast3r} & 29.22 & 54.09 & 62.47 & 79.69 & 222 \\  %
\vggto{}~\citep{wang2026vggtomega} + VGGSfM BA~\citep{wang2024vggsfm} & 40.46 & 69.87 & 79.64 & 97.02 & 126 \\  %
EPO~\citep{epo2026} (\vggto{} init) & 48.34 & 76.09 & 84.19 & \trd 98.16 & \trd 10.0 \\  %
\blast{}~\citep{leroy2026blast3r} & 54.59 & 74.92 & 80.53 & 91.09 & 21.8 \\  %
DF-SfM~\citep{he2024dfsfm} & 71.91 & 77.39 & 78.59 & 81.17 & 959 \\  %
GLUEMAP~\citep{pan2026gluemap} & 76.37 & \trd 88.03 & \trd 91.28 & 97.33 & 329 \\  %
Dense-SfM~\citep{lee2025densesfm} & 77.03 & 86.59 & 89.08 & 93.16 & 3712 \\  %
COLMAP~\citep{schonberger2016structure} + LoMa-G~\citep{nordstrom2026loma} & \trd 78.36 & 87.20 & 89.31 & 93.08 & 189 \\  %
\midrule
\vggto{}~\citep{wang2026vggtomega} (init) & 22.97 & 57.27 & 70.93 & 95.75 & 1.5 \\  %
\method{}              & \snd 86.97 & \snd 95.26 & \snd 97.13 & \snd 99.90 & \fst 3.9 \\  %
\method{} (HR)         & \fst 88.64 & \fst 95.93 & \fst 97.54 & \fst 99.92 & \snd 8.8 \\  %
\bottomrule
\end{tabular}
}
\end{table}

%% file: tab/texturepoor_pose.tex
\begin{table}[t]
\caption{\textbf{Texture-Poor}~\citep{he2024dfsfm}.
Mean-of-per-bag relative-pose AUC (\%) at 3/5/10$^\circ$ and mean seconds per bag.
Weak texture challenges matching; off-center cropped images are out-of-distribution for most feed-forward models.
}
\label{tab:texturepoor}
\centering\small
\setlength{\tabcolsep}{4.5pt}
\resizebox{\linewidth}{!}{\begin{tabular}{@{}lrrrr@{}}
\toprule
Method & @3$^\circ$ & @5$^\circ$ & @10$^\circ$ & Time (s) \\
\midrule
MASt3R-SfM~\citep{duisterhof2025mast3r} & 7.10 & 18.08 & 42.44 & \missing \\
LoFTR+DF-SfM~\citep{he2024dfsfm} & 26.07 & 35.77 & 45.43 & \missing \\
RoMa~\citep{edstedt2024roma}+Dense-SfM~\citep{lee2025densesfm} & 49.94 & 66.23 & 81.41 & \missing \\
MV-RoMa~\citep{lee2026mvroma} & 51.79 & 66.77 & 81.74 & \missing \\
EPO~\citep{epo2026} (\vggto{} init) & 6.11 & 12.87 & 30.38 & \snd 11.2 \\  %
GLUEMAP~\citep{pan2026gluemap} (\vggto{}) & 17.74 & 26.76 & 45.23 & 49.9 \\
\vggto{}~\citep{wang2026vggtomega} + VGGSfM BA & 44.45 & 61.31 & 77.88 & 27.1 \\  %
\blast{}~\citep{leroy2026blast3r} & \trd 58.61 & \trd 73.37 & \trd 86.05 & \trd 12.0 \\  %
COLMAP~\citep{schonberger2016structure} + LoMa-G~\citep{nordstrom2026loma} & \snd 59.42 & \snd 74.02 & \snd 86.42 & 14.4 \\  %
\midrule
\vggto{} (init)        & 3.68 & 12.21 & 37.80 & 0.3 \\  %
\method{}              & \fst 66.33 & \fst 78.93 & \fst 89.33 & \fst 1.6 \\  %
\bottomrule
\end{tabular}}
\end{table}

%% file: tab/tum_pose.tex
\begin{table}[t]
\caption{\textbf{TUM RGB-D}~\citep{sturm2012tum}.
ATE RMSE (cm) and average time per sequence.
This dataset has strong rolling shutter; modelling it explicitly improves accuracy beyond the calibrated setting, where the provided undistorted frames make rolling shutter harder to compensate.
}
\label{tab:tum}
\centering\small
\setlength{\tabcolsep}{3.5pt}
\resizebox{\linewidth}{!}{%
\begin{tabular}{@{}llccccccccc|c|r@{}}
\toprule
& Method & \texttt{\small 360} & \texttt{\small desk} & \texttt{\small desk2} & \texttt{\small floor} & \texttt{\small plant} & \texttt{\small room} & \texttt{\small rpy} & \texttt{\small teddy} & \texttt{\small xyz} & \textbf{Avg.} & Time (s) \\
\midrule
    \cellcolor{groupgray} & ORB-SLAM3~\citep{orbslam3} & $\times$ & 1.7 & 21.0 & $\times$ & 3.4 & $\times$ & $\times$ & $\times$ & \trd 0.9 & N/A &  \\
    \cellcolor{groupgray} & DPV-SLAM~\citep{dpvslam} & 11.2 & 1.8 & 2.9 & 5.7 & 2.1 & 33.0 & 3.0 & 8.4 & 1.0 & 7.6 & \snd 25 \\
    \cellcolor{groupgray} & DROID-SLAM~\citep{teed2021droid} & 11.1 & 1.8 & 4.2 & 2.1 & 1.6 & \trd 4.9 & 2.6 & 4.8 & 1.2 & 3.8 & \fst 23 \\
    \cellcolor{groupgray} & \blast{}~\citep{leroy2026blast3r} & \snd 5.2 & \trd 1.4 & \trd 2.4 & \trd 2.0 & 1.3 & 5.1 & \trd 2.0 & \snd 2.6 & \trd 0.9 & \trd 2.5 & 384 \\
    \cellcolor{groupgray} & VidMap~\citep{pataki2026vidmap} & \trd 5.5 & 1.6 & 2.5 & 2.1 & \trd 1.1 & \snd 3.6 & 2.1 & \trd 3.2 & 1.1 & \trd 2.5 & 214 \\
    \cellcolor{groupgray} & \method{} & 5.6 & \snd 1.3 & \snd 2.0 & \snd 1.7 & \snd 0.9 & \snd 3.6 & \snd 1.9 & \snd 2.6 & \snd 0.8 & \snd 2.3 & \trd 29 \\
    \multirow{-7}{*}{\cellcolor{groupgray}\rotatebox[origin=c]{90}{\textit{Calibrated}}} & \textbf{\method{} (rolling shutter)} & \fst 1.7 & \fst 1.0 & \fst 1.0 & \fst 1.0 & \fst 0.8 & \fst 1.9 & \fst 0.6 & \fst 1.6 & \fst 0.5 & \fst 1.1 & 33 \\
\midrule
    \cellcolor{groupgray} & CUT3R~\citep{cut3r} & 17.4 & 59.2 & 54.6 & 66.2 & 46.7 & 91.1 & 5.1 & 84.5 & 12.9 & 48.6 & \fst 7 \\
    \cellcolor{groupgray} & MASt3R-SLAM~\citep{mast3rslam} & 7.0 & 3.2 & 5.5 & 5.6 & 3.5 & 11.8 & 4.1 & 11.6 & 2.0 & 6.0 & 29 \\
    \cellcolor{groupgray} & VGGT-SLAM 2.0~\citep{maggio2026vggtslam2} & \trd 5.1 & 4.0 & 5.3 & 11.1 & 4.5 & 7.3 & 2.6 & 4.5 & 10.6 & 6.1 & \snd 9 \\
    \cellcolor{groupgray} & LingBot-Map~\citep{chen2026lingbotmap} & 8.7 & 2.8 & 3.9 & 5.5 & 2.9 & 5.4 & 2.4 & 3.4 & 1.5 & 4.1 & \trd 20 \\
    \cellcolor{groupgray} & AMB3R~\citep{wang2025amb3r} & \snd 4.5 & 1.8 & 2.8 & 3.7 & 3.4 & \trd 5.2 & 2.6 & 5.2 & \trd 1.1 & 3.4 & 54 \\
    \cellcolor{groupgray} & ViPE~\citep{vipe} & 8.0 & 2.8 & 4.2 & 9.2 & 2.8 & 7.0 & 2.5 & 6.0 & 1.3 & 4.9 & 149 \\
    \cellcolor{groupgray} & \blast{}~\citep{leroy2026blast3r} & 5.7 & 1.8 & 2.9 & \trd 1.8 & 2.2 & 5.8 & 2.5 & \trd 3.2 & \trd 1.1 & \trd 3.0 & 455 \\
    \cellcolor{groupgray} & VidMap~\citep{pataki2026vidmap} & 5.5 & \trd 1.7 & \trd 2.6 & 2.5 & \trd 1.1 & 6.8 & \trd 2.1 & 3.3 & \trd 1.1 & \trd 3.0 & 420 \\
    \cellcolor{groupgray} & \vggto{}-Chunk~\citep{wang2026vggtomega} (init) & 9.3 & 3.8 & 4.7 & 8.4 & 3.3 & 18.1 & 2.1 & 4.4 & 1.0 & 6.1 & 15 \\
    \cellcolor{groupgray} & \method{} & 5.2 & \snd 1.3 & \snd 2.0 & \snd 1.4 & \snd 0.9 & \snd 3.8 & \snd 2.0 & \snd 2.4 & \snd 1.0 & \snd 2.2 & 30 \\
    \multirow{-11}{*}{\cellcolor{groupgray}\rotatebox[origin=c]{90}{\textit{Uncalibrated}}} & \textbf{\method{} (rolling shutter)} & \fst 1.4 & \fst 0.9 & \fst 1.0 & \fst 0.9 & \fst 0.8 & \fst 1.3 & \fst 0.6 & \fst 1.5 & \fst 0.5 & \fst 1.0 & 34 \\
\bottomrule
\end{tabular}}
\end{table}

%% file: tab/eth3d_slam_pose.tex
\begin{table}[t]
\caption{\textbf{ETH3D-SLAM}~\citep{schops2019bad}. ATE RMSE (cm) and average time per sequence.
Fast feed-forward methods are inaccurate; the most accurate methods are an order of magnitude slower.
}
\label{tab:eth3dslam}
\centering\small
\setlength{\tabcolsep}{3.5pt}
\resizebox{\linewidth}{!}{%
\begin{tabular}{@{}lcccccccc|c|r@{}}
\toprule
Method & {\footnotesize cables1} & {\footnotesize camshake1} & {\footnotesize einstein1} & {\footnotesize plant1} & {\footnotesize plant2} & {\footnotesize sofa1} & {\footnotesize table3} & {\footnotesize table7} & \textbf{Avg.} & Time (s) \\
\midrule
    VGGT-SLAM 2.0~\citep{maggio2026vggtslam2} & 41.3 & 2.7 & 4.5 & 3.8 & 1.9 & 7.6 & 4.7 & 6.2 & 9.1 & \fst 4 \\
    LingBot-Map~\citep{chen2026lingbotmap} & 19.6 & 3.0 & 4.1 & 2.0 & 1.3 & 5.7 & 4.5 & 4.2 & 5.6 & \snd 12 \\
    AMB3R~\citep{wang2025amb3r} & 2.8 & 2.6 & 1.8 & 0.8 & 0.9 & 3.0 & 5.9 & 2.8 & 2.6 & 33 \\
    ViPE~\citep{vipe} & \snd 1.3 & 2.1 & 1.1 & \snd 0.3 & \trd 0.4 & \trd 1.5 & \trd 1.2 & 4.4 & 1.5 & 104 \\
    \blast{}~\citep{leroy2026blast3r} & \trd 1.5 & \trd 1.5 & \trd 0.9 & \trd 0.4 & \snd 0.3 & 1.7 & 1.9 & \trd 1.8 & \trd 1.2 & 401 \\
    VidMap~\citep{pataki2026vidmap} & \snd 1.3 & \snd 1.4 & \snd 0.4 & \snd 0.3 & \fst 0.2 & \fst 0.3 & \snd 0.5 & \snd 0.6 & \snd 0.6 & 298 \\
    \vggto{}-Chunk~\citep{wang2026vggtomega} (init) & 6.5 & 1.7 & 1.4 & 0.5 & 0.5 & 4.0 & 2.2 & 2.2 & 2.4 & 12 \\  %
    \textbf{\method{}} & \fst 0.9 & \fst 1.1 & \fst 0.3 & \fst 0.2 & \fst 0.2 & \snd 0.5 & \fst 0.4 & \fst 0.4 & \fst 0.5 & \trd 23 \\
\bottomrule
\end{tabular}}
\end{table}

%% file: tab/depth_pixel.tex
\begin{table}[tb]
\caption{\textbf{Per-pixel depth} on 50 held-out ScanNet++ scenes and 13 ETH3D scenes, estimated poses, every pixel with ground truth.}
\label{tab:supp-depth}
\centering\small
\setlength{\tabcolsep}{7pt}
\begin{tabular}{@{}lrrrrrr@{}}
\toprule
& \multicolumn{3}{c}{ScanNet++} & \multicolumn{3}{c}{ETH3D} \\
\cmidrule(lr){2-4}\cmidrule(l){5-7}
Method & AbsRel $\downarrow$ & $\delta{<}1.03$ $\uparrow$ & $\delta{<}1.25$ $\uparrow$ & AbsRel $\downarrow$ & $\delta{<}1.03$ $\uparrow$ & $\delta{<}1.25$ $\uparrow$ \\
\midrule
\multicolumn{7}{@{}l}{\textit{One scale per scene}} \\
\vggto{} & 0.0446 & 0.624 & 0.975 & 0.0099 & 0.958 & 0.999 \\
\method{} BA & 0.0329 & 0.814 & 0.976 & 0.0042 & 0.984 & 0.999 \\
\method{} fused & \textbf{0.0280} & \textbf{0.875} & 0.976 & \textbf{0.0035} & \textbf{0.990} & 0.999 \\
\midrule
\multicolumn{7}{@{}l}{\textit{One scale per image}} \\
\vggto{} & 0.0333 & 0.794 & 0.976 & 0.0082 & 0.965 & 0.999 \\
\method{} BA & 0.0312 & 0.823 & 0.976 & 0.0041 & 0.984 & 0.999 \\
\method{} fused & \textbf{0.0265} & \textbf{0.882} & 0.976 & \textbf{0.0034} & \textbf{0.990} & 0.999 \\
\bottomrule
\end{tabular}
\end{table}

%% file: fig/video_cost_breakdown.tex
\input{fig/video_cost_measured_numbers}
\begin{figure}[tb]
\begin{minipage}[c]{0.52\linewidth}
\centering
\includegraphics[width=\linewidth]{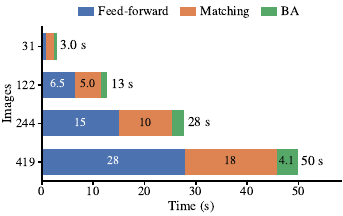}
\end{minipage}\hfill
\begin{minipage}[c]{0.44\linewidth}
\caption{\textbf{Time by stage}, measured on one RTX~5090 for \vcmNVideos{} ETH3D-SLAM videos~(\cref{tab:eth3dslam}).
With our accelerated dense BA, it is the cheapest stage (\vcmOursBAShareMin--\vcmOursBAShareMax\,\% of the total) and never a bottleneck.
The lightweight matching decoder makes matching comparable to, and even cheaper than, the feed-forward backbone pass itself.}
\label{fig:video_cost}
\end{minipage}
\end{figure}

%% file: fig/video_cost_measured_numbers.tex
\newcommand{\vcmNVideos}{4}
\newcommand{\vcmImagesMin}{31}
\newcommand{\vcmImagesMax}{419}
\newcommand{\vcmOursAtMin}{3.0}
\newcommand{\vcmOursAtMax}{50}
\newcommand{\vcmOursBAShareMin}{8}
\newcommand{\vcmOursBAShareMax}{16}
\newcommand{\vcmOursFFShareAtMin}{31}
\newcommand{\vcmOursFFShareAtMax}{56}

%% file: tab/backbone_ablation.tex
\begin{table}[tb]
\caption{\textbf{Backbone ablation} on ETH3D. The same decoder, refiner and dense BA on three frozen trunks, started
either from a common \vggto{} initialisation or from each trunk's own prediction. Pose AUC (\%).
With a common init the final accuracy is nearly identical; with own init, Pi3X drops because one scene's poses are grossly wrong and BA cannot recover.}
\label{tab:backbone}
\centering\small
\setlength{\tabcolsep}{7pt}
\begin{tabular}{@{}lrrrcrrr@{}}
\toprule
& \multicolumn{3}{c}{\vggto{} init} && \multicolumn{3}{c}{Own init} \\
\cmidrule{2-4}\cmidrule{6-8}
Trunk & @$1^\circ$ & @$3^\circ$ & @$5^\circ$ && @$1^\circ$ & @$3^\circ$ & @$5^\circ$ \\
\midrule
\vggto{}~\citep{wang2026vggtomega} & \textbf{88.60} & \textbf{95.91} & \textbf{97.53} && \textbf{88.60} & \textbf{95.91} & \textbf{97.53} \\
Pi3X~\citep{wang2026pi3} & 88.40 & 95.68 & 97.37 && 85.47 & 93.15 & 94.88 \\
DVLT~\citep{burzio2026dejaview} & 88.45 & 95.80 & 97.44 && 88.54 & 95.82 & 97.46 \\
\bottomrule
\end{tabular}
\end{table}

%% file: tab/gpuba.tex
\begin{table}[tb]
\caption{\textbf{GPU bundle adjustment on dense matches.} Runtime in ms / iteration (slowdown relative to ours in parentheses) on one RTX~5090. Ours uses the Cauchy loss, while the baselines use L2 (\cref{tab:supp-droid} compares them under the same L2 objective).
TUM-cal / TUM-uncal: calibrated and uncalibrated TUM RGB-D settings.}
\label{tab:supp-gpuba}
\centering\small
\setlength{\tabcolsep}{5pt}
\begin{tabular}{@{}lrrrrrr@{}}
\toprule
& \multicolumn{3}{c}{Runtime (ms / iteration) $\downarrow$} & \multicolumn{3}{c}{Peak memory (GiB) $\downarrow$} \\
\cmidrule(lr){2-4}\cmidrule(l){5-7}
Method & ETH3D-25 & TUM-cal-9 & TUM-uncal-9 & ETH3D & TUM-cal & TUM-uncal \\
\midrule
\textbf{\method{}} & \textbf{1.70} & \textbf{11.6} & \textbf{14.1} & \textbf{1.5} & \textbf{3.7} & \textbf{3.8} \\
DROID-SLAM & 5.13 (3.0$\times$) & 100 (8.6$\times$) & -- & 2.2 & 8.4 & -- \\
DroidCalib & 26.7 (16$\times$) & -- & 1{,}235 (88$\times$) & 2.3 & -- & 11 \\
MegBA & 26.3 (15$\times$) & 315 (27$\times$) & OOM on 1/9 & 11 & 28 & OOM \\
BAE & 100 (59$\times$) & OOM on 8/9 & OOM on 9/9 & 21 & OOM & OOM \\
\bottomrule
\end{tabular}
\end{table}

%% file: sec/conclusion.tex
\section{Conclusion}
\label{sec:conclusion}

We have shown that dense matching and dense bundle adjustment can refine feed-forward 3D predictions both efficiently and accurately.
The correspondence information is already present in the feed-forward features; a lightweight decoder extracts it by sharing per-view computation across all edges.
The regular pixel grid and fixed view graph, without track merging, provide aligned memory access that renders problem construction memory-bound, so dense BA with millions of observations typically costs less than the matching that produces them.
By representing the geometry explicitly as reprojection residuals rather than implicit network weights, \method{} can naturally model calibrated depth uncertainty and accommodate lens distortion and rolling shutter without retraining.

\method{} consistently improves accuracy across four pose benchmarks, three backbones, and per-pixel depth on ScanNet++ and ETH3D, setting the state of the art on ETH3D, Texture-Poor, TUM, and ETH3D-SLAM.
A component-swap ablation confirms that both the matcher and the dense BA contribute.

%% file: sec/statements.tex
\subsection*{AI use statement}

In this work, we used generative AI tools for polishing, retrieval and discovery, research ideation and execution, and to draft sections of the paper.
We have not used generative AI tools for generating synthetic datasets or proving mathematical claims,
and the rest of the required disclosure tasks are not applicable to this work.
We have reviewed all AI-assisted work. LLM-generated code was verified and tested for correctness by 2 authors. We take responsibility for the final content of this work,
including text, claims or artifacts produced with the aid of generative AI.

\subsection*{Ethics statement}

No ethics concerns with image matching.

\subsection*{Reproducibility statement}

The full code and training pipeline will be made publicly available.

\subsubsection*{Acknowledgments}

We thank Zador Pataki for the evaluation of VidMap, helpful discussions, and advice about writing.

%% file: sec/appendix_tap.tex
\section{Initialising and training the match decoder}
\label{sec:supp-train}

The match decoder reads one block of a frozen trunk and starts from a copy of that block~(\cref{sec:supp-tap}).
\Cref{sec:supp-recipe} gives the data, losses and optimisation of the \vggto{} decoder used throughout the paper.

\subsection{Choosing the trunk block}
\label{sec:supp-tap}

\input{fig/supp_lda_tap}

The matching adapter (\cref{sec:matching}) reads one block of a frozen trunk, and a block whose tokens do not separate corresponding patches from the rest leaves the decoder little to recover.
Ranking blocks by the raw cosine similarity of their tokens, the usual criterion, conflates the information a block holds with the basis it is expressed in.
We instead rank blocks with a closed-form discriminative probe.
For every block we fit a Fisher linear discriminant on frozen patch tokens: it whitens by the covariance of token differences between corresponding patches and keeps the 128 directions along which a query patch differs most from non-matching patches of the other image.
The probe is fitted on 1600 image pairs and scored on 50 scene-disjoint pairs from each of MegaDepth, ScanNet++ and BlendedMVS, two views per forward pass, with every trunk at the resolution its matcher trains at.
The score is the share of covisible query patches whose nearest neighbour under the probe lies within one patch of the ground-truth match (R@1), and the share more than eight patches away, the gross errors that bundle adjustment cannot reject.
For reference we also score canonical correlation analysis, a linear map fitted without negatives, and raw cosine.

\Cref{fig:supp-lda-tap} shows a late plateau on every trunk: layers 15 to 19 of \vggto{}, blocks 30 to 35 of Pi3X and loop steps 6 to 11 of DVLT lie within $0.01$ R@1 of the probe's peak.
Raw cosine ranks the same blocks differently.
On \vggto{} it peaks at the first layer of the plateau with R@1 $0.51$, against $0.81$ for the probe on that layer; on Pi3X it peaks below the plateau, at block 28.
The best block differs between the three datasets but stays inside the plateau, so R@1 alone does not single out a block.
On \vggto{} we break the tie by the gross-outlier rate: layer 17 lowers it from $0.81\%$ at layer 15 to $0.46\%$ and has the fewest gross outliers on all three datasets.
On Pi3X we take block 31, the R@1 peak of the three-dataset mean ($0.78$); it is a global-attention block, so the representation has just been mixed across views.

The looped adapter is a copy of the selected block (on Pi3X, of the local and global pair that ends at it), applied to the frozen output just before that block and initialised as an identity.
Its input is therefore layer 16 of \vggto{}, inside the plateau, and block 29 of Pi3X, just below it (R@1 $0.75$, with $1.34\%$ gross outliers against $0.72\%$ at block 31).
DVLT is itself a looped transformer, so its adapter continues DVLT's own loop from step 6, inside its plateau (R@1 $0.695$ against $0.697$ at the peak, step 8).

\subsection{Training recipe}
\label{sec:supp-recipe}

\input{tab/supp_training}

\paragraph{Parameters.}
The \vggto{} trunk stays frozen through layer 16, and the looped adapter starts from layer 17 as described above.
The adapter, the stride-4 and local descriptor heads and the token-level matchability head hold $51.1$\,M trainable parameters, $26.7$\,M of them in the adapter.
Refinement uses the released \romao{} refiner~\citep{nordstrom2026romaomega} without further training, and training never differentiates through bundle adjustment.

\paragraph{Data.}
The decoder trains on seven datasets with depth maps and camera poses: MegaDepth~\citep{li2018megadepth}, AerialMegaDepth~\citep{vuong2025aerialmegadepth}, BlendedMVS~\citep{yao2020blendedmvs}, Hypersim~\citep{roberts2021hypersim}, ScanNet++~\citep{yeshwanth2023scannetpp}, TartanAir~\citep{wang2020tartanair} and Map-free~\citep{arnold2022mapfree}.
Each dataset reserves up to eight evenly spaced scenes for validation.
MegaDepth also drops the two scenes of the MegaDepth-1500 test set~\citep{sun2021loftr}, and MegaDepth and AerialMegaDepth drop the eight scenes that show landmarks of the IMC benchmark~\citep{jin2021imc}.
A training sample is a window of $N$ consecutive views from a 128-view random walk over the covisibility graph of one scene.
The index holds $676$k walks, at most 4000 per scene: 68k from MegaDepth, 115k from AerialMegaDepth, 98k from BlendedMVS, 42k from Hypersim, 125k from ScanNet++, 158k from TartanAir and 70k from Map-free.
Datasets carry equal weight, and a walk from a scene with $n_s$ walks is drawn with probability proportional to $n_s^{-0.75}$, so the share of a scene grows only as $n_s^{1/4}$ and large scenes do not dominate.
$N$ is drawn per micro-batch with probability proportional to $N^{-1/2}$ on $[2,32]$, which covers the pairwise case and the many-view context of deployment.
Images keep their aspect ratio and are resized to about 1024 tokens of $16{\times}16$ pixels, for example $416{\times}624$ for a $2{:}3$ image.
The only augmentation is a horizontal flip applied to all views of a sample together.

\paragraph{Batch.}
Each of four GPUs processes $\lfloor 32/N \rfloor$ samples per step, about 32 images.
A sample with few views contains few pairs, so for $N \le 5$ the image budget grows with the inverse square root of the number of ordered pairs, up to 64 images at $N{=}2$.
One step therefore covers about 128 images, without gradient accumulation.
The losses supervise every ordered pair of views within a sample.

\paragraph{Losses.}
The global loss is the cross-entropy between the softmax of stride-4 descriptor similarities over all target cells and a bilinear target on the four cells around the ground-truth match.
The local loss applies the same bilinear target on the $3{\times}$ finer lattice inside the $13{\times}13$ window, and adds the generalised Charbonnier penalty of RoMa~\citep{edstedt2024roma} ($\alpha{=}0.5$, $c{=}10^{-3}$ in normalised image coordinates) on the soft-argmax coordinate.
Both terms use 1024 covisible query cells per pair; a query whose ground truth falls outside its window keeps only the global loss.
Auxiliary correspondence losses on the token grid train the coarse branch of the head, and a covisibility loss with weight $0.01$ trains the matchability head; every other term has weight 1.
Ground-truth correspondences and covisibility come from the dataset depths and cameras.

\paragraph{Optimisation.}
AdamW~\citep{loshchilov2019adamw} runs 90k steps with the warmup-stable-decay schedule of \citet{hagele2024scaling} (\cref{tab:supp-train}).
Unlike a cosine schedule, its constant phase fixes no horizon in advance: training continues at a constant rate until the decay starts, so the run can be extended without a restart.
The adapter step count $K$ is drawn once per step and shared by all GPUs, which keeps $K$ selectable at inference~(\cref{sec:matching}).
We evaluate the exponential moving average of the weights after the final step rather than an intermediate checkpoint.
Training takes 49 hours on four RTX 5090 GPUs, including periodic validation.

\paragraph{Other trunks.}
The Pi3X and DVLT decoders of \cref{tab:backbone} use the same data, batch, losses and optimiser for 30k steps with a cosine schedule.
Their 14-pixel patches take $518$-pixel images at 1369 tokens, so they see about as many pixels as \vggto{} at 1024 tokens.

%% file: fig/supp_lda_tap.tex
\begin{figure}[t]
  \centering
  \includegraphics[width=\linewidth]{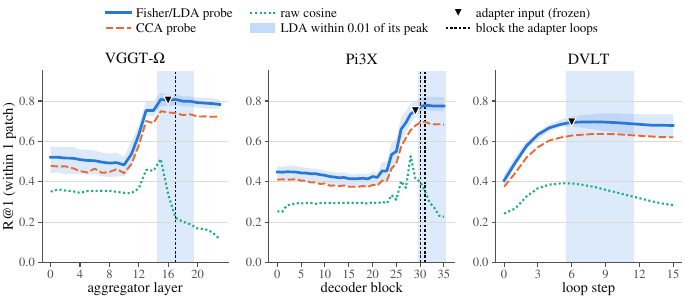}
  \caption{\textbf{Which trunk block to read.}
    R@1 of three linear read-outs of frozen patch tokens for every block of each trunk, the share of covisible query patches whose nearest neighbour lies within one patch of the ground-truth match.
    Curves average MegaDepth, ScanNet++ and BlendedMVS (50 scene-disjoint pairs each); the envelope around the Fisher/LDA curve spans the three datasets.
    Blue band: blocks within $0.01$ of the Fisher/LDA peak.
    Triangle: frozen input of the matching adapter; dashed lines: the block (\vggto{}) or block pair (Pi3X) the looped adapter is initialised from; DVLT's adapter continues DVLT's own loop.
    Raw cosine peaks at or below the start of the plateau and declines after it, while the discriminative probe stays close to its peak through the last block, so a cosine sweep would pick Pi3X block 28, outside the plateau.}
  \label{fig:supp-lda-tap}
\end{figure}

%% file: tab/supp_training.tex
\begin{table}[t]
\caption{\textbf{Training settings} of the \vggto{} match decoder.
With the trunk frozen, 51.1\,M parameters train in two days on four GPUs.}
\label{tab:supp-train}
\centering\small
\begin{tabular}{@{}ll@{}}
\toprule
Setting & Value \\
\midrule
Trainable parameters & $51.1$\,M, of which $26.7$\,M in the looped adapter; trunk frozen \\
Views per sample & $N$ with $p(N) \propto N^{-1/2}$ on $[2,32]$ \\
Samples per GPU and step & $\lfloor 32/N \rfloor$, about 32 images; up to 64 images for $N \le 5$ \\
GPUs, accumulation & 4 RTX 5090, none; about 128 images per step \\
Input size & aspect ratio kept, about 1024 tokens of $16^2$ pixels (e.g.\ $416{\times}624$) \\
Optimiser & AdamW, weight decay $0.01$, gradient norm clipped at 1 \\
Learning rate & $4\times10^{-4}$ \\
Schedule & linear warm-up for 1k steps, constant to 72k, $1-\sqrt{t}$ decay to 0 at 90k \\
Steps & 90k \\
Adapter steps & $K = 3 + \operatorname{round}(9b)$, $b \sim \mathrm{Beta}(2,5)$, $\mathbb{E}[K] = 5.6$, one draw per step \\
Precision & bfloat16 autocast in trunk and adapter, float32 heads and losses \\
Weight averaging & exponential moving average, decay $0.999$; final average evaluated \\
Wall-clock & 49\,h, 1.7--1.8\,s per step, including validation \\
\bottomrule
\end{tabular}
\end{table}

%% file: sec/appendix_uncertainty.tex
\section{Depth uncertainty}
\label{sec:supp-uncertainty}

\paragraph{Calibration without ground truth.}
The uncertainty in \cref{eq:uncertainty-depth}, expressed in log depth as $\sigma = \sqrt{\Sigma_{\depth}}/\depth$, is the inverse square root of the cost's curvature with respect to log depth.
Its level is determined by the cost weights, while the actual noise differs between scenes and between pixels.
We calibrate it from quantities that every reconstruction has, without ground truth.
Let $B$ be the sum of squared reprojection residuals of a pixel over its $n$ observations, weighted by confidence and the robust weight, and $\kappa = \sum B / \sum (2n - 1)$ the noise variance of the scene.
The residual variance of the pixel, shrunk towards that of the scene, is $s^2 = (2\kappa + B)/(2n + 1)$.
The calibrated uncertainty is
\begin{equation}
  \tilde\sigma = \sigma\,\frac{s}{\sqrt{\kappa}}, \qquad
  \sigma_{\mathrm{cal}} = \sqrt{\kappa}\;\tilde\sigma_{\mathrm{med}} \left(\frac{\tilde\sigma}{\tilde\sigma_{\mathrm{med}}}\right)^{\beta},
  \label{eq:sigma-cal}
\end{equation}
where $\tilde\sigma_{\mathrm{med}}$ is the median over the scene.
For $\beta = 1$, $\sigma_{\mathrm{cal}} = \sigma s$, the uncertainty of the solver rescaled by the measured noise of the pixel.
The exponent $\beta$ corrects the shape.
A pixel of view $i$, lifted with its depth and projected into a neighbouring view $j$, lands at a depth that differs from the depth map of $j$ by $\Delta$ in log depth.
If the errors of the two views were independent, $\Delta$ would have variance $a^2\sigma_i^2 + \sigma_j^2$, where $a$ is the derivative of the log depth in view $j$ with respect to the log depth in view $i$.
We fit $\sigma' = e^{\alpha}\tilde\sigma^{\beta}$ per scene so that $\Delta$, normalised by this prediction, has unit robust standard deviation in every decile of $\tilde\sigma$.
Only $\beta$ is kept.
The errors of neighbouring views are correlated, so the differences underestimate the level $\alpha$, and $\sqrt{\kappa}$ sets the level instead.
The consolidation of \cref{sec:supp-fusion} weights the depths with $\sigma_{\mathrm{cal}}$.

\begin{figure}[!b]
  \centering
  \includegraphics[width=0.9\linewidth]{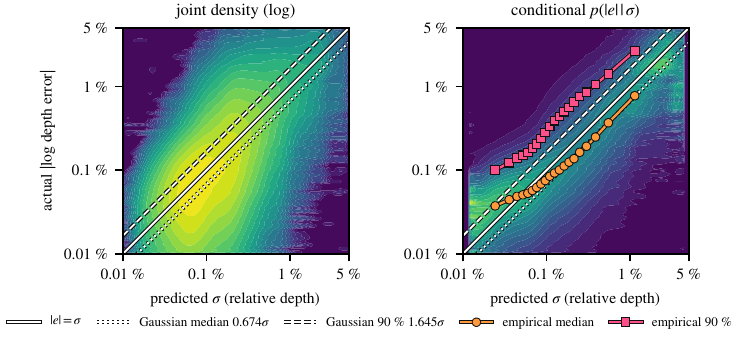}
  \caption{\textbf{Calibration of the depth uncertainty on ETH3D.}
    Calibrated uncertainty $\sigma_{\mathrm{cal}}$ of the direct BA depth against its log-depth error $|e|$ with respect to the laser scan, 100k pixels per scene over the 13 training scenes.
    The window $\sigma_{\mathrm{cal}}, |e| \leq 5\%$ holds $97.0\%$ of the pixels; $2.4\%$ have $\sigma_{\mathrm{cal}} > 5\%$ and $0.7\%$ have $|e| > 5\%$.
    Left: joint density.
    Right: density of $|e|$ given $\sigma_{\mathrm{cal}}$, with the empirical median and 90\% quantile per bin of $\sigma_{\mathrm{cal}}$.
    White lines: $|e| = \sigma$, and the median ($0.674\sigma$) and 90\% quantile ($1.645\sigma$) of a calibrated Gaussian.
    The median error follows the calibrated prediction across two orders of magnitude, while the 90\% quantile lies above it because the error tail is heavier than Gaussian.}
  \label{fig:supp-sigma-kde}
\end{figure}

\begin{figure}[t]
  \centering
  \includegraphics[width=\linewidth]{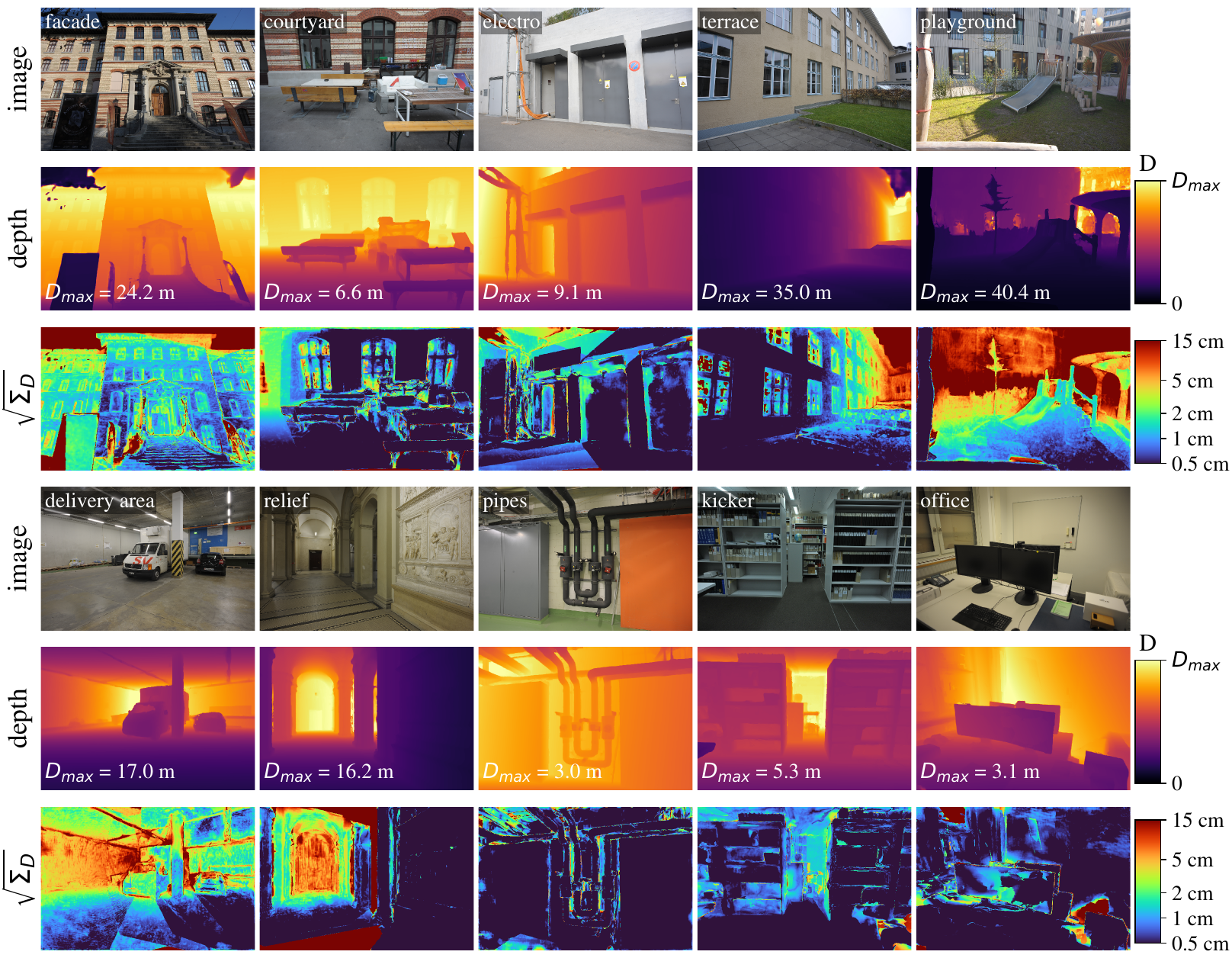}
  \caption{\textbf{Dense depth and calibrated uncertainty on ETH3D.}
    For ten training scenes: an image, the direct BA depth with ground-truth poses, scaled to the 99.5\% quantile $D_{max}$ of each view, and the calibrated standard deviation $\sqrt{\Sigma_D} = \sigma_{\mathrm{cal}}\,D$ in metres.
    The uncertainty is low on surfaces that many views observe at a wide baseline, and high on windows, at sky borders and on distant surfaces.
    Filtering by uncertainty removes these regions first.}
  \label{fig:supp-depth-sigma}
\end{figure}

\paragraph{Evaluation.}
We compare $\sigma_{\mathrm{cal}}$ of the direct BA depth with the laser depth on the 13 ETH3D training scenes, with ground-truth poses as in \cref{sec:supp-dense} and 100k pixels per scene.
For a calibrated uncertainty, the normalised log-depth error $e/\sigma$ has unit standard deviation.
Its robust standard deviation is $1.04$ with $\sigma_{\mathrm{cal}}$ and $0.70$ with the uncalibrated $\sigma$, which is thus too large for typical pixels.
Calibration also improves the ranking, raising the rank correlation between the uncertainty and $|e|$ from $0.45$ to $0.55$.
\Cref{fig:supp-sigma-kde} shows the densities.
The median error follows the median of a calibrated Gaussian, $0.674\,\sigma_{\mathrm{cal}}$, over two orders of magnitude of $\sigma_{\mathrm{cal}}$.
The tail is heavier than Gaussian, with $82\%$ of the errors within $1.96\,\sigma_{\mathrm{cal}}$ instead of $95\%$.
\Cref{fig:supp-depth-sigma} shows the depth and $\sigma_{\mathrm{cal}}$ for ten scenes.

%% file: sec/appendix_fusion.tex
\section{Depth fusion}
\label{sec:supp-fusion}

This section details the formulation and constants of the depth fusion in \cref{sec:fusion}, using the calibrated uncertainty $\sigma_{\mathrm{cal}}$ from \cref{sec:supp-uncertainty}.
Every step operates on log depth, so each tolerance below is a fraction of depth, and the same constants are used in all experiments.

\paragraph{Prior blend.}
The BA regularises depth with the feed-forward prior at a fixed weight~(\cref{sec:dba}), although the accuracy of the prior varies between views.
In each view $i$, we compare the prior with the BA depth over the pixels with $\sigma_{\mathrm{cal}} < 1\%$: the median of their log ratio gives the scale of the prior, and their robust spread $\sigma_{\mathrm{p},i}$ ($1.4826$ times the median absolute deviation) gives its accuracy.
Each pixel then minimises, independently of its neighbours, a quadratic data term around the BA log depth $x_0$ with curvature $\sigma_{\mathrm{cal}}^{-2}$ plus a Cauchy prior term (scale $0.3$) with weight $\tilde c/\sigma_{\mathrm{p},i}^2$, where $\tilde c$ is the confidence of the prior.
A linear term compensates for the gradient of the original BA prior at $x_0$, so the blend replaces that prior rather than adding to it.
Five reweighting iterations suffice, since each is a closed-form step per pixel.

\paragraph{Projective fusion.}
View $j$ is a candidate for view $i$ when more than $1\%$ of a stride-16 subsample of pixels of $i$, projected at their depths, land on the surface of $j$ within $5\%$.
A pixel of $i$ at depth $d$ looks up $j$ by projecting its 3D point, which has depth $z_j$ in $j$, and reading the depth map $\tilde d_j$ bilinearly.
The look-up is refused if the point is behind $j$ or outside the image, if the ray is nearly parallel to the image plane of $j$, or if the bilinear and nearest reads differ by more than $2\%$, which marks a depth edge.
Four steps along the ray move $d$ to where it meets the surface of $j$, and the intersection gives an estimate $d^*$ whose uncertainty is that of $j$ transferred onto the ray of $i$.
The residual $\ell = \log(\tilde d_j / z_j)$ at the original depth is divided by the gain $g = \partial \log z_j / \partial \log d$, so that it measures a fraction of the depth of the pixel from any viewpoint.
With the uncertainties $\sigma$ of the pixel and $s$ of the hit, the gate is
\begin{equation}
  \tau = \operatorname{clamp}\!\left(3\sqrt{\sigma^2 + s^2 + 0.002^2},\; 0.05,\; 0.25\right),
  \label{eq:fusion-gate}
\end{equation}
and a hit on an unconstrained pixel of $j$ (without matches) uses the lower bound.
The hit supports the pixel if $|\ell/g| < \tau$, violates it if $\ell/g \geq \tau$, since $j$ then sees through the point, and is occluded if $\ell/g \leq -\tau$.
The pixel's own estimate and every converged supporting hit are candidates.
The four with the smallest uncertainty are kept, and a candidate votes only if its uncertainty is at most twice the smallest $\sigma_{\min}$, so a coarse estimate from a distant view never overrides a close one.
The fused depth is the weighted median of the votes, with weights $w_v = (\sigma_v^2 + \sigma_{\mathrm{f}}^2)^{-1}$ and $\sigma_{\mathrm{f}} = 5\cdot 10^{-4}$, and its uncertainty is
\begin{equation}
  \sigma_{\mathrm{fused}} = \max\!\left(\Big(\textstyle\sum_v w_v\Big)^{-1/2},\; \sigma_{\min}/\sqrt{2}\right).
  \label{eq:fusion-sigma}
\end{equation}
The floor limits the gain from agreement between views whose errors are correlated to a halving of the smallest variance.

\paragraph{Rescue.}
A pixel whose depth is wrong finds no support at that depth, so the vote cannot move it.
For every pixel without a supporting hit from a constrained pixel, a line search places 96 depth hypotheses log-uniformly within a factor of $1.35$ around its depth.
Each hypothesis looks up every candidate view once, counting only constrained pixels of that view, and scores the views that support it within $2\%$ minus those that see through it.
The best hypothesis is accepted if at least two views support it and the score is positive, and the pixel is then fused again from that depth with its own estimate excluded.
A pixel that moves by more than $0.3$ in log depth from its blended depth keeps the blended depth.
The rescue leaves the uncertainty unchanged.

\paragraph{Cost.}
A fused Triton kernel casts one block of source pixels through all its candidate views in registers.
On one RTX 5090 at the $832{\times}1248$ resolution of our ETH3D depth maps, the three steps of the depth stage average 2.1\,s per scene over the 13 scenes: 0.17\,s for fixed-camera BA, 1.5\,s for uncertainty calibration, and 0.44\,s for fusion.
These times exclude loading stored matches from disk, which adds 3.1\,s per scene in our evaluation but is avoided when keeping matches in memory.

%% file: sec/appendix_dense.tex
\section{Dense point clouds on ETH3D}
\label{sec:supp-dense}

\begin{figure}[t]
  \centering
  \includegraphics[width=\linewidth]{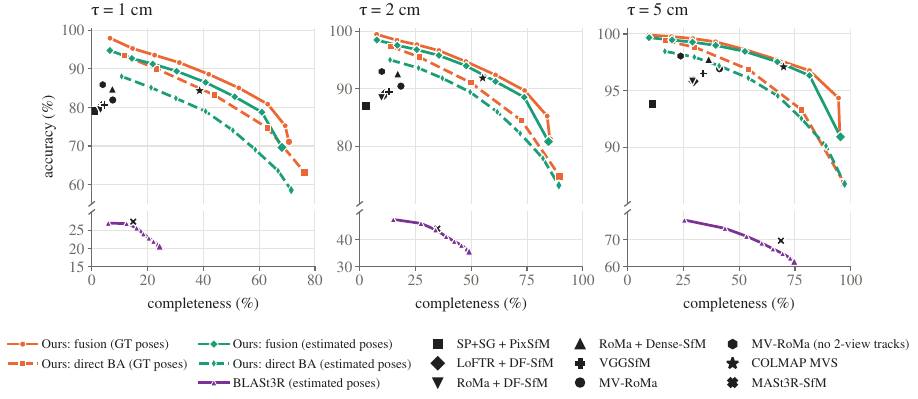}
  \caption{\textbf{Triangulation on ETH3D, with and without known poses.}
    Accuracy against completeness at 1, 2 and 5\,cm (official ETH3D evaluator, mean over the 13 training scenes); each curve keeps the most certain fraction of its points, from 10\% to all points.
    Orange curves and black marks use the ground-truth poses and intrinsics.
    Green curves start from the poses and focal length that \method{} estimates (\cref{sec:pose}), and purple shows \blast{}~\citep{leroy2026blast3r} ranked by its confidence; both are mapped onto the scan by a similarity transform on the camera centres and one rigid ICP.
    The lower strip below the axis break holds \blast{} and MASt3R-SfM~\citep{duisterhof2025mast3r}.
    With ground-truth poses, direct BA dominates every published triangulation method, and fusion suffers less from limited track length and matches or surpasses COLMAP MVS~\citep{schonberger2016pixelwise}.
    With estimated poses, fusion is still more accurate and more complete than every published triangulation method at every threshold.}
  \label{fig:supp-posefree}
\end{figure}

\paragraph{Protocol with known poses.}
Following DF-SfM~\citep{he2024dfsfm}, we fix the ground-truth poses and intrinsics on the 13 ETH3D training scenes~\citep{schops2017eth3d}, and score the triangulated points against the laser scans at 1, 2 and 5\,cm with the official ETH3D evaluator.
Every point carries a predicted uncertainty~(\cref{eq:uncertainty-depth}), so we report a curve that keeps the most certain fraction~(\cref{fig:supp-posefree}).

\paragraph{Point cloud and curve.}
We apply a $1\%$ depth-consistency filter following standard practice in multi-view stereo methods.
Every valid pixel is back-projected with the fixed cameras.
The points of a scene are ranked by their metric uncertainty, $\sigma$ times the distance to the camera centre, and the curve keeps the most certain fraction, then all points with finite uncertainty, then all points.
The fused $\sigma$ orders the points well but is not a calibrated interval, so we use it only for ranking.
\paragraph{Protocol without known poses.}
\method{} estimates the poses and one focal length shared by all images as in \cref{sec:pose}, solves one depth per refined pixel ($832{\times}1248$ per view) with these poses frozen, and fuses the depths as in \cref{sec:fusion}.
The calibration of \cref{sec:supp-uncertainty} is fitted on the cross-view differences of this run, so no step before the evaluation reads the ground truth.
\blast{}~\citep{leroy2026blast3r} runs its released offline setting for ETH3D (512 pixels, one shared camera).
We score its depth maps ($336{\times}512$) after its own outlier removal and rank its points by its confidence.
Both clouds are mapped into the frame of the scan by the similarity transform that aligns the estimated camera centres with the ground-truth ones, followed by one rigid ICP onto the scan (10\,cm correspondence distance, 2\,cm subsampling).
Accuracy and completeness come from the official evaluator.
We also measure the distance from each point to the nearest scan point, capped at 1\,m, over the points where the scanner has evidence, that is, the points the evaluator does not mark as unobserved.
For fusion, this covers the points with finite uncertainty.
The median and mean are taken per scene and averaged over the 13 scenes.

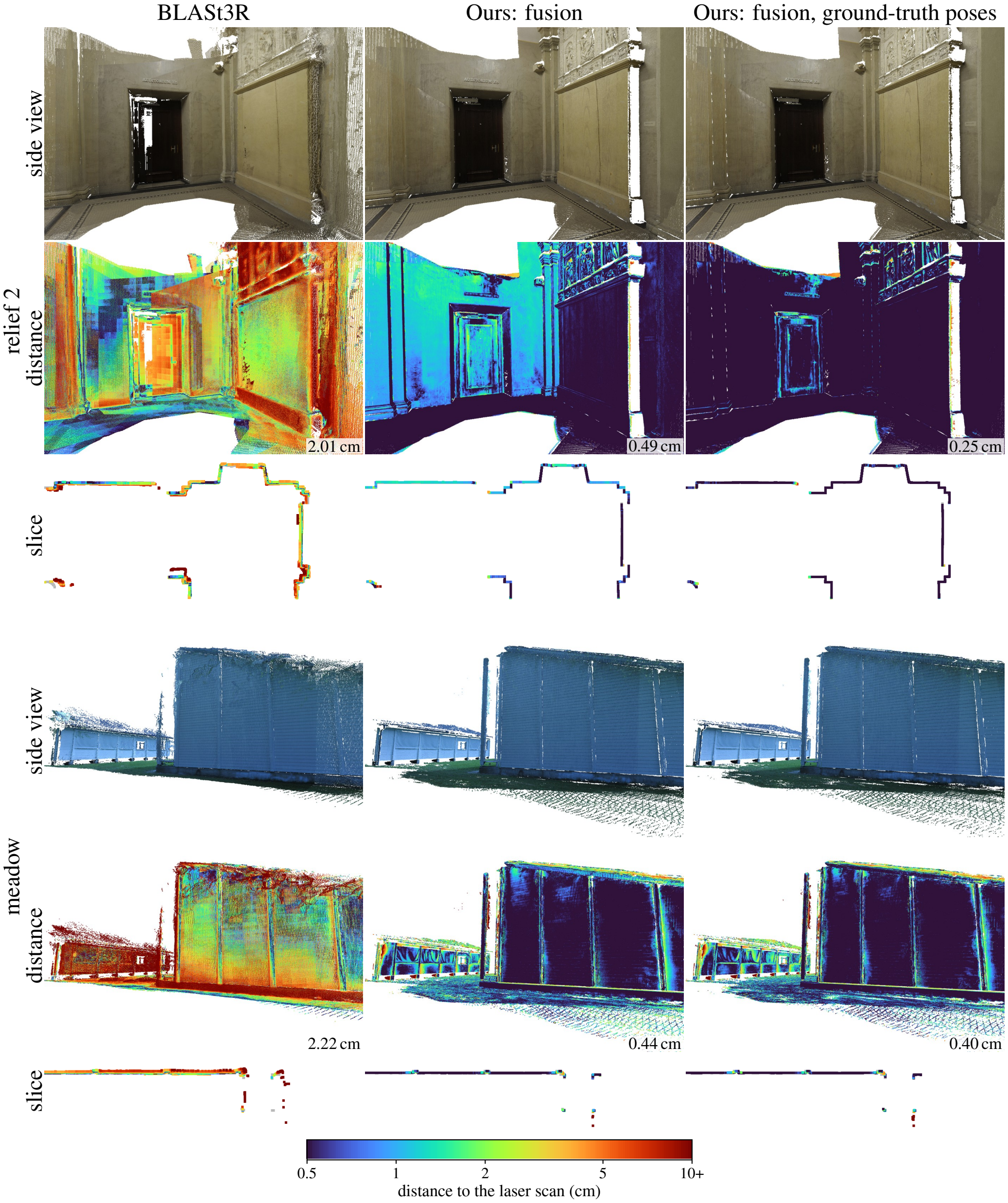
\begin{figure}[p]
  \centering
  \input{fig/supp_dense_a}
  \caption{\textbf{Dense reconstruction without known poses: relief 2 and meadow.}
    Columns: \blast{} and \method{} with fusion, both from estimated poses and aligned by the camera centres and one ICP, and \method{} with fusion from ground-truth poses.
    Per scene, the rows show a side view in colour, the same view coloured by the distance of each point to the scan with the median over the whole scene in the corner, and a zoomed horizontal slice seen from above (4\,cm thick, 1\,m above the ground; the scan in grey beneath).
    Both scenes are seen from behind one input camera.
    Only points where the scanner has evidence are drawn, so floaters in space the scanner saw as empty remain.
    From estimated poses, our fused points lie four to five times closer to the scan than those of \blast{} at the median.}
  \label{fig:supp-dense-a}
\end{figure}

\begin{figure}[t]
  \centering
  \input{fig/supp_dense_b}
  \caption{\textbf{Dense reconstruction without known poses: facade}, seen from above, drawn as in \cref{fig:supp-dense-a}.
    From estimated poses, our fused points lie sixteen times closer to the scan than those of \blast{} at the median.}
  \label{fig:supp-dense-b}
\end{figure}
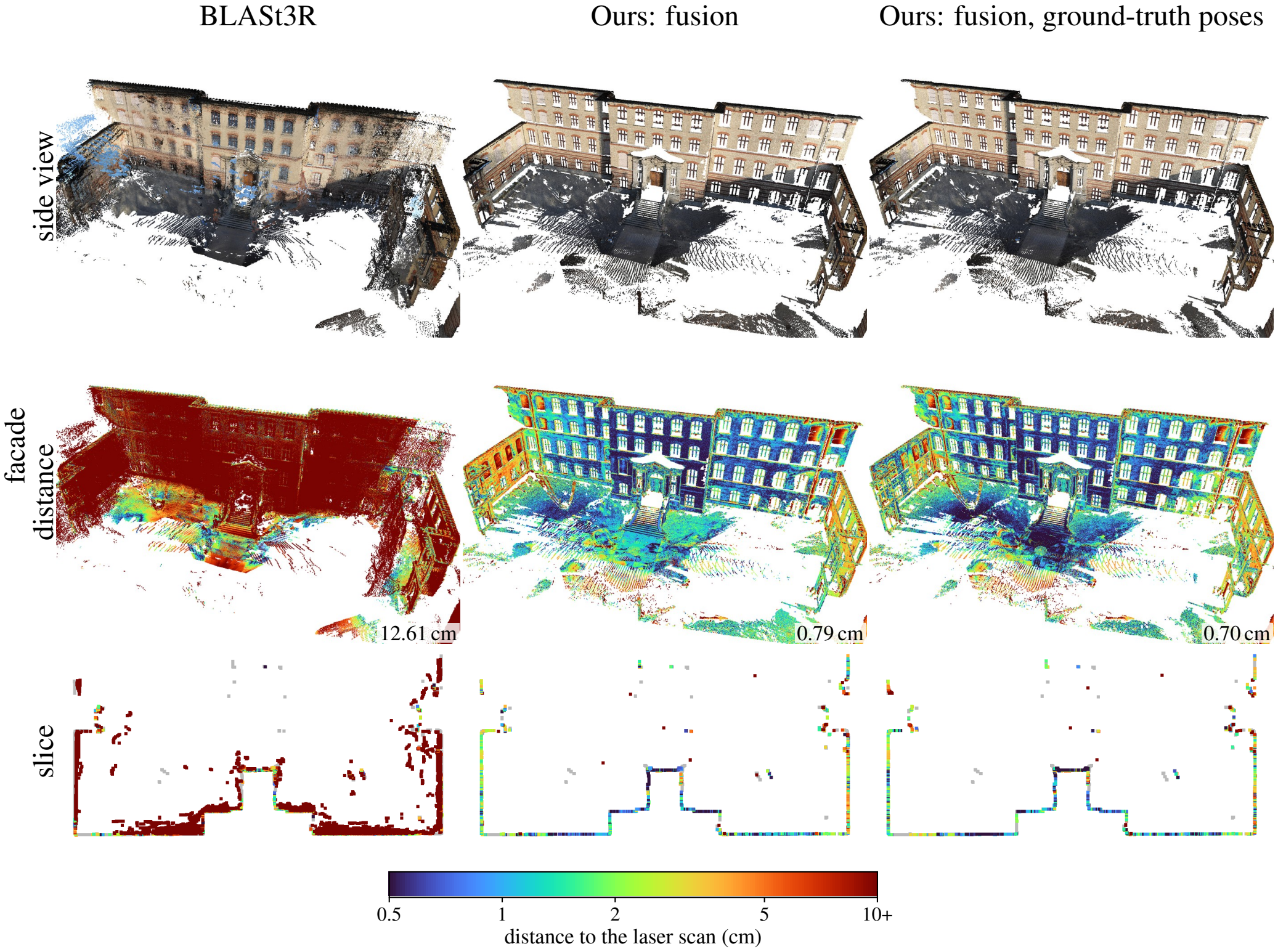

\paragraph{Results.}
With ground-truth poses, the direct BA curve (dense BA before fusion) already dominates every published sparse triangulation method at every threshold~(\cref{fig:supp-posefree}).
With fusion~(\cref{sec:fusion}), the dense cloud matches or surpasses COLMAP MVS~\citep{schonberger2016pixelwise}.
The dense matches come almost for free, since the matcher already runs for pose estimation, and the additional refinement and fusion take about two seconds per scene~(\cref{sec:supp-fusion}).
\Cref{fig:supp-posefree} also shows the curves from estimated poses and those of \blast{}.
From estimated poses, fusion is more accurate and more complete than every published triangulation method at every threshold, although those use the ground-truth poses.
\Cref{tab:supp-dense} keeps all points.
From estimated poses, fusion lies 0.42\,cm from the scan at the median and 0.70\,cm on average, against 0.36 and 0.64\,cm from ground-truth poses and 2.99 and 6.55\,cm for \blast{}.
Our measurement of \blast{} agrees with its own evaluation, which compares to per-image ground-truth point maps instead of the scan and reports 2.6\,cm median and 6.9\,cm mean accuracy on the same 13 scenes.
\Cref{fig:supp-dense-a,fig:supp-dense-b} show three scenes, following the side views and horizontal slices of the \blast{} appendix.
In the slices, the walls of \blast{} form bands several centimetres thick, while ours follow the scan.

\begin{table}[!ht]
  \caption{\textbf{Dense reconstruction on ETH3D without known poses, all points kept.}
    Mean over the 13 training scenes.
    Accuracy and completeness from the official evaluator; distance from each point to the laser scan over the points where the scanner has evidence (for fusion, those with finite uncertainty).
    Estimated poses: similarity transform on the camera centres and one rigid ICP onto the scan.
    Ground-truth poses: the protocol with known poses above.
    Bold: best with estimated poses.
    From estimated poses, fusion is seven times closer to the scan than \blast{} at the median and within 0.1\,cm of the ground-truth-pose result.}
  \label{tab:supp-dense}
  \centering
  \small
  \input{tab/supp_dense_tabular}
\end{table}

%% file: tab/supp_dense_tabular.tex
\begin{tabular}{@{}llcccccccc@{}}
\toprule
 & & \multicolumn{3}{c}{Accuracy (\%)} & \multicolumn{3}{c}{Completeness (\%)} & \multicolumn{2}{c}{Distance (cm)} \\
\cmidrule(lr){3-5}\cmidrule(lr){6-8}\cmidrule(l){9-10}
Method & Poses & 1\,cm & 2\,cm & 5\,cm & 1\,cm & 2\,cm & 5\,cm & median & mean \\
\midrule
\blast{} & estimated & 20.6 & 35.6 & 62.0 & 24.3 & 49.0 & 74.7 & 2.99 & 6.55 \\
Ours: direct BA & estimated & 58.6 & 73.2 & 86.8 & \textbf{71.5} & \textbf{89.2} & \textbf{97.2} & 0.51 & 1.32 \\
Ours: fusion & estimated & \textbf{69.6} & \textbf{80.8} & \textbf{90.9} & 68.2 & 84.6 & 95.4 & \textbf{0.42} & \textbf{0.70} \\
\midrule
Ours: direct BA & ground truth & 63.1 & 74.8 & 86.8 & 76.3 & 89.7 & 97.0 & 0.39 & 1.22 \\
Ours: fusion & ground truth & 71.1 & 81.2 & 90.8 & 70.7 & 85.2 & 95.2 & 0.36 & 0.64 \\
\bottomrule
\end{tabular}

%% file: fig/supp_dense_a.tex
{\setlength{\tabcolsep}{0.5pt}\renewcommand{\arraystretch}{0}%
\ifdefined\dpw\else\newlength\dpw\fi\setlength\dpw{0.31\linewidth}%
\newcommand{\dlab}[2]{\rotatebox{90}{\makebox[#1][c]{\footnotesize #2}}}%
\newcommand{\dtag}[2]{\begin{tikzpicture}[baseline=(i.south)]\node[inner sep=0,outer sep=0](i){#1};\node[anchor=south east,inner sep=0.7pt,fill=white,fill opacity=0.8,text opacity=1,font=\fontsize{6.5}{6.5}\selectfont] at (i.south east){#2};\end{tikzpicture}}%
\begin{tabular}{@{}c@{\hspace{2.5pt}}cccc@{}}
& & \footnotesize\strut \blast{} & \footnotesize\strut Ours: fusion & \footnotesize\strut Ours: fusion, ground-truth poses \\[1pt]
 & \dlab{0.6667\dpw}{side view} & \includegraphics[width=\dpw]{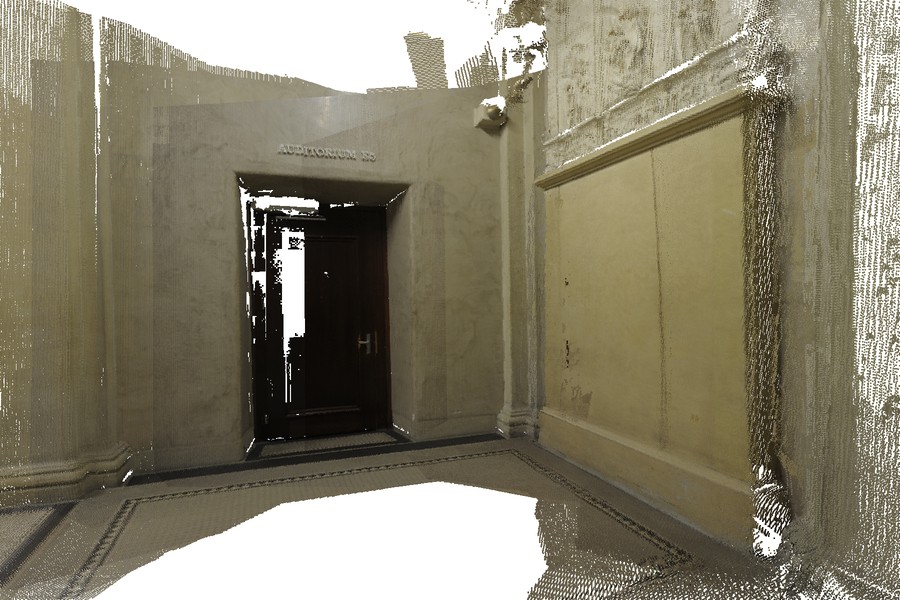} & \includegraphics[width=\dpw]{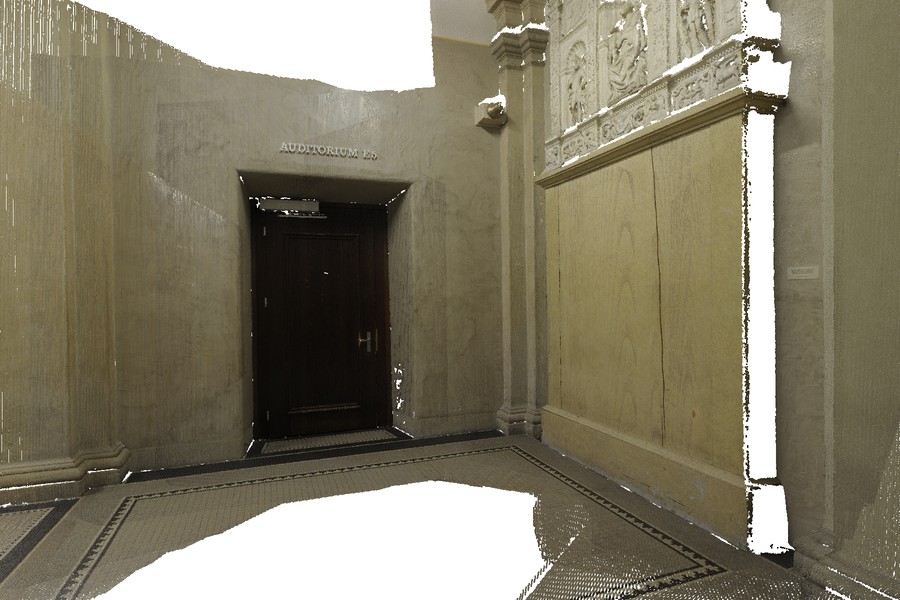} & \includegraphics[width=\dpw]{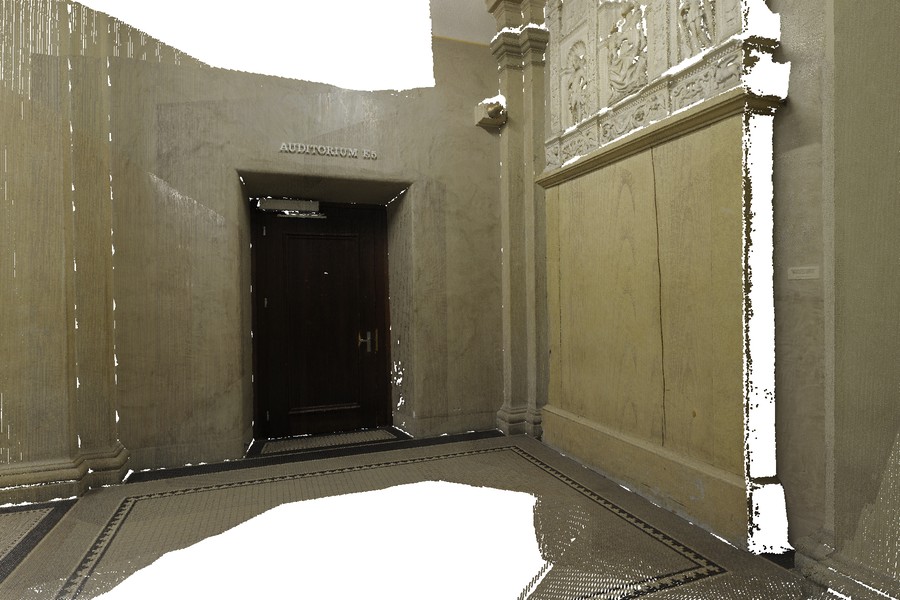} \\[1pt]
 & \dlab{0.6667\dpw}{distance} & \dtag{\includegraphics[width=\dpw]{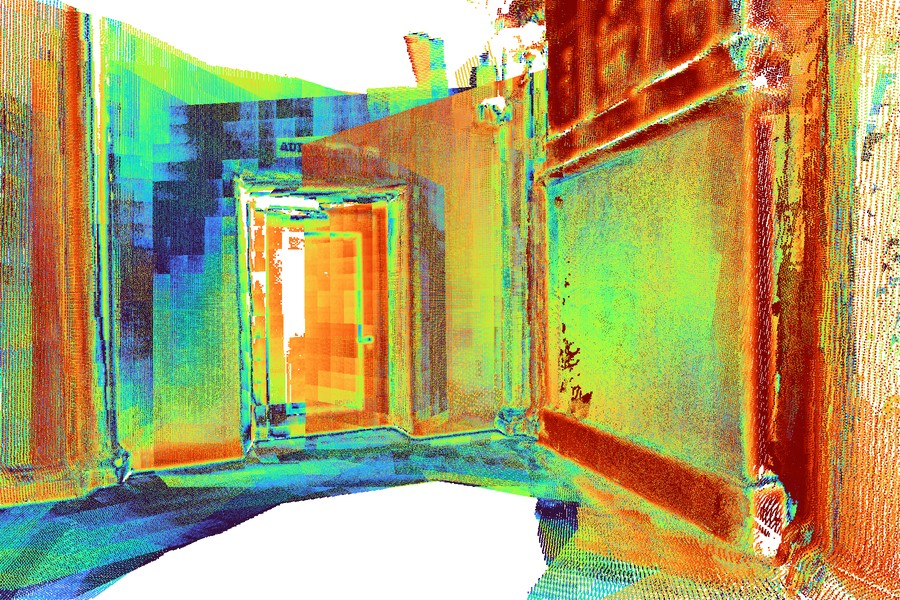}}{2.01\,cm} & \dtag{\includegraphics[width=\dpw]{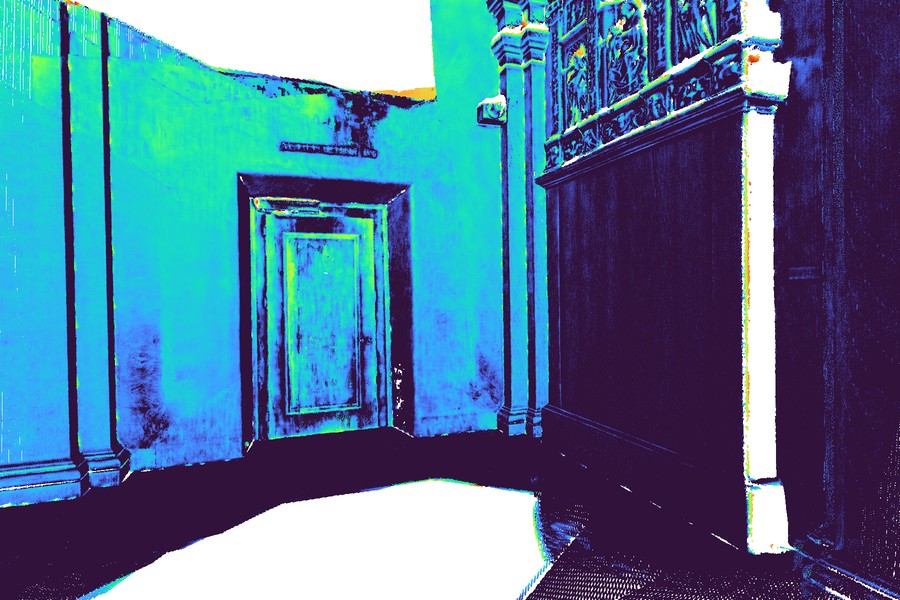}}{0.49\,cm} & \dtag{\includegraphics[width=\dpw]{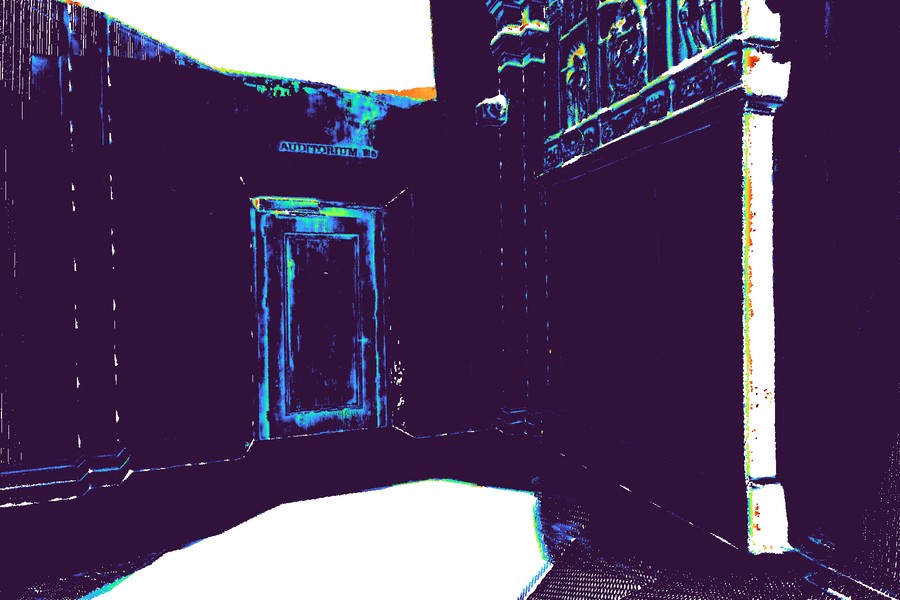}}{0.25\,cm} \\[1pt]
\smash{\rotatebox{90}{\makebox[\dimexpr1.8289\dpw+2pt\relax][c]{\footnotesize relief 2}}} & \dlab{0.4956\dpw}{slice} & \includegraphics[width=\dpw]{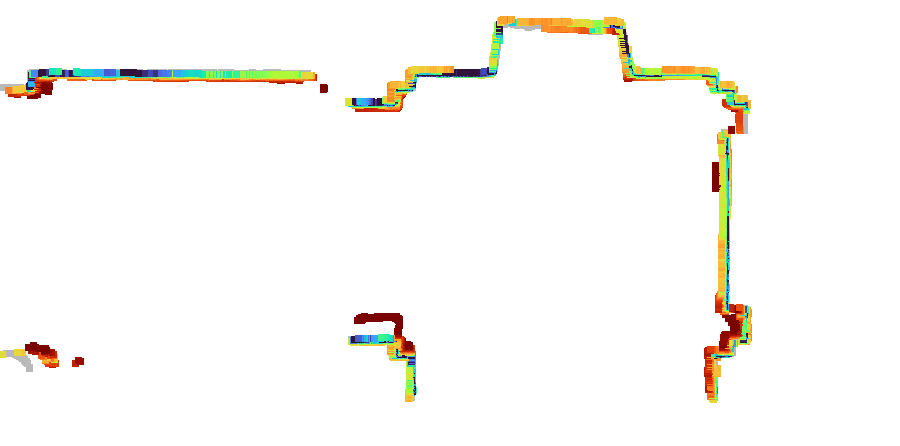} & \includegraphics[width=\dpw]{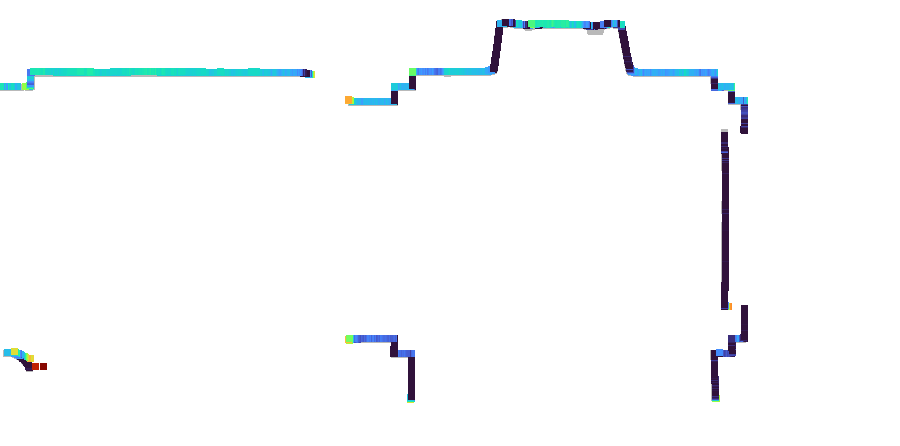} & \includegraphics[width=\dpw]{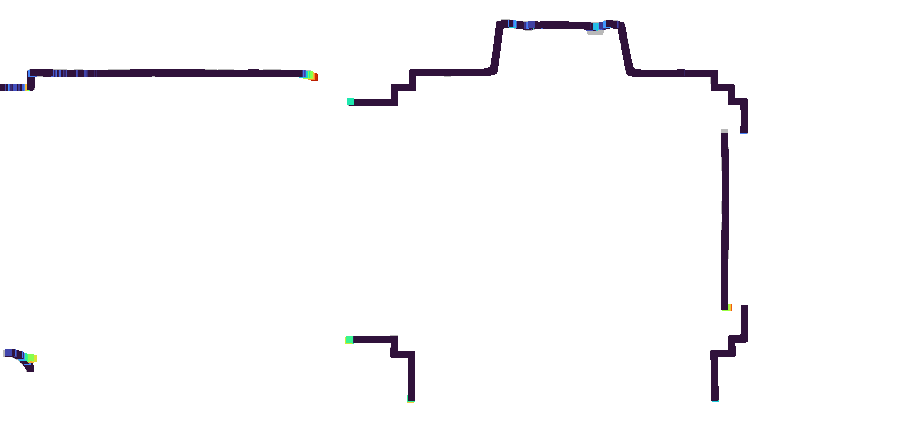} \\[4pt]
 & \dlab{0.6667\dpw}{side view} & \includegraphics[width=\dpw]{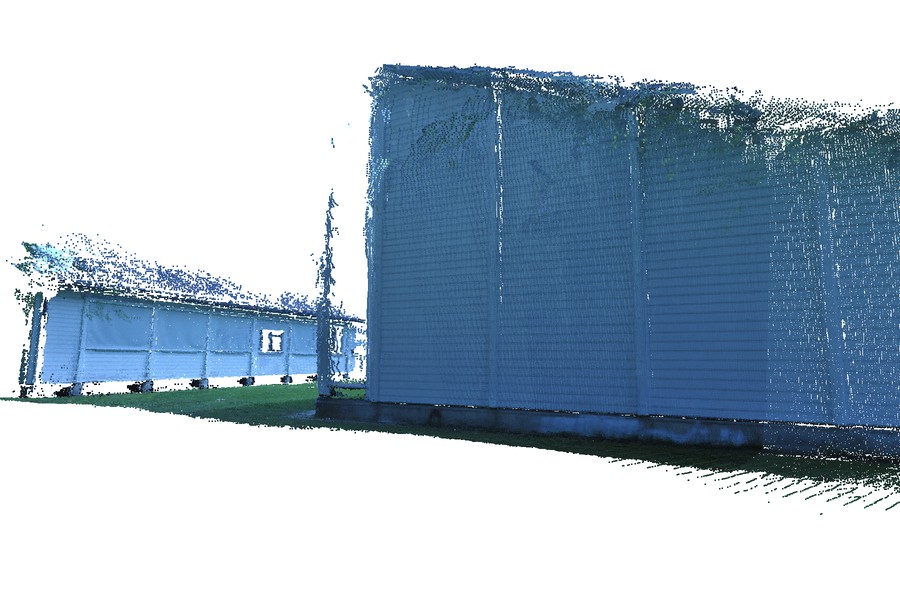} & \includegraphics[width=\dpw]{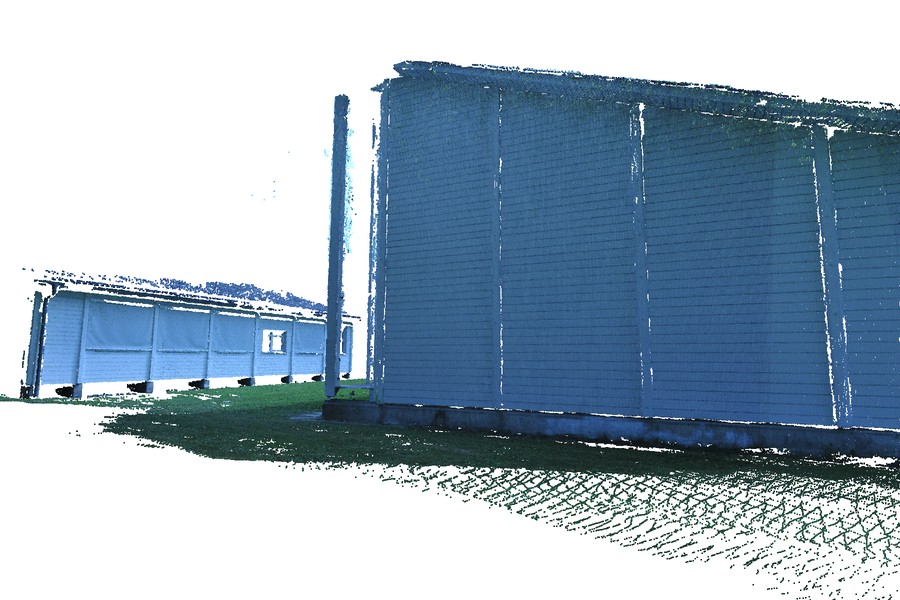} & \includegraphics[width=\dpw]{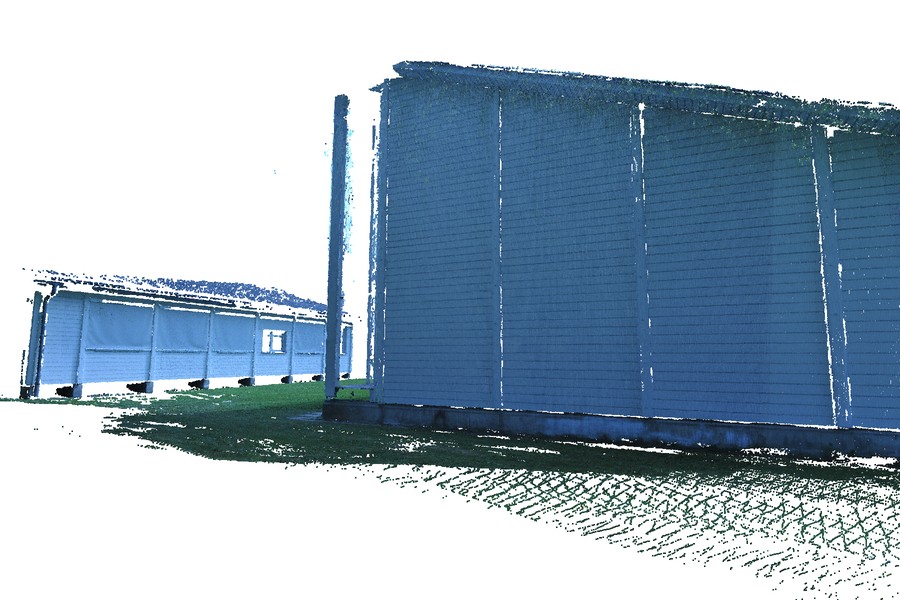} \\[1pt]
 & \dlab{0.6667\dpw}{distance} & \dtag{\includegraphics[width=\dpw]{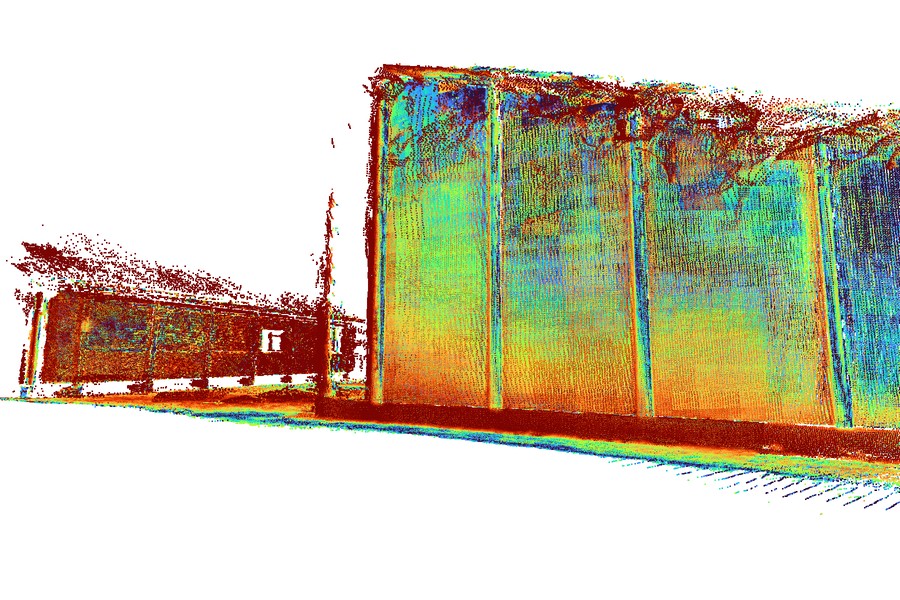}}{2.22\,cm} & \dtag{\includegraphics[width=\dpw]{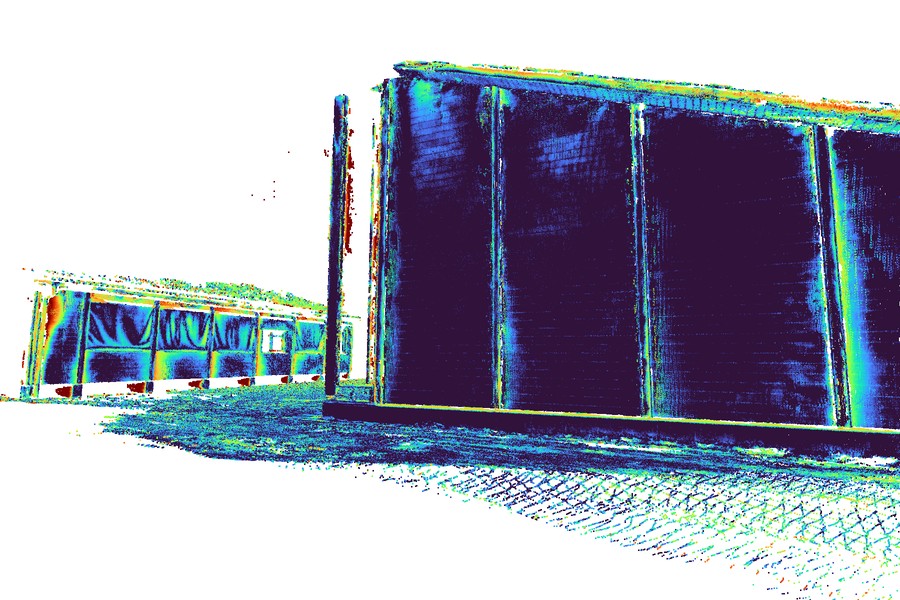}}{0.44\,cm} & \dtag{\includegraphics[width=\dpw]{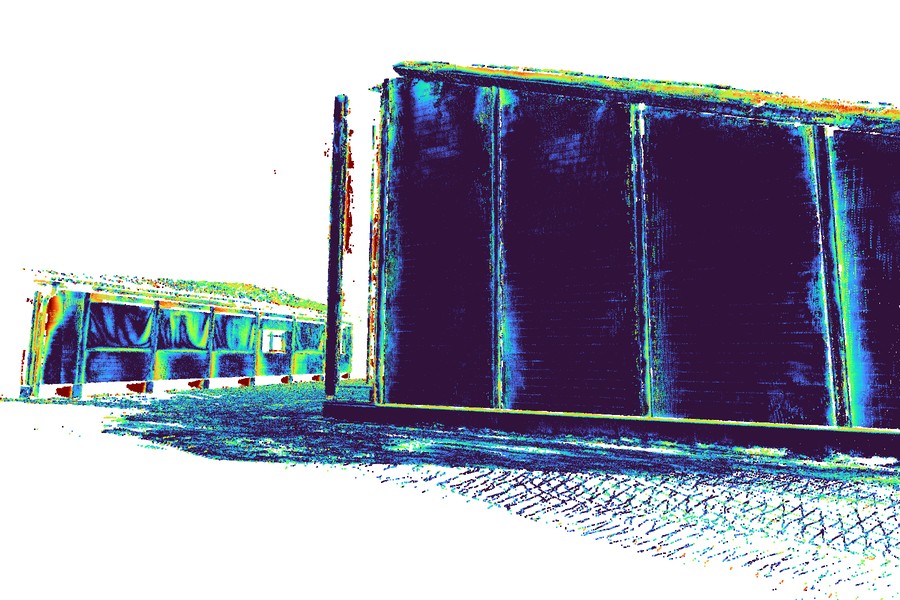}}{0.40\,cm} \\[1pt]
\smash{\rotatebox{90}{\makebox[\dimexpr1.5644\dpw+2pt\relax][c]{\footnotesize meadow}}} & \dlab{0.2311\dpw}{slice} & \includegraphics[width=\dpw]{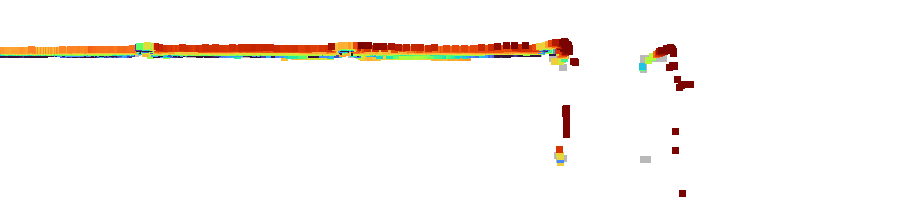} & \includegraphics[width=\dpw]{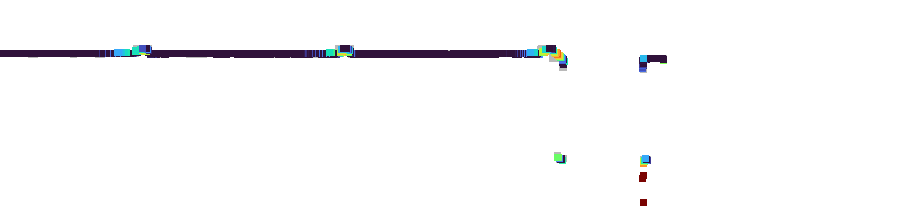} & \includegraphics[width=\dpw]{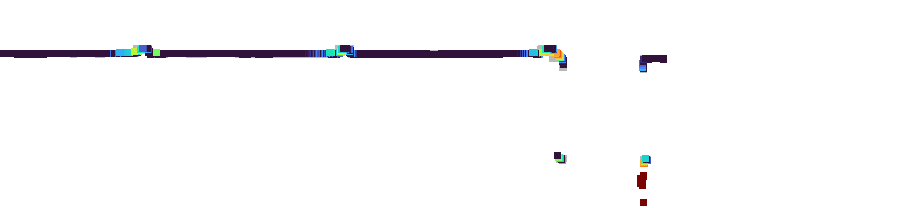} \\
\end{tabular}}\\[3pt]
\includegraphics[width=0.4\linewidth]{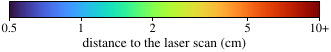}

%% file: fig/supp_dense_b.tex
{\setlength{\tabcolsep}{0.5pt}\renewcommand{\arraystretch}{0}%
\ifdefined\dpw\else\newlength\dpw\fi\setlength\dpw{0.31\linewidth}%
\newcommand{\dlab}[2]{\rotatebox{90}{\makebox[#1][c]{\footnotesize #2}}}%
\newcommand{\dtag}[2]{\begin{tikzpicture}[baseline=(i.south)]\node[inner sep=0,outer sep=0](i){#1};\node[anchor=south east,inner sep=0.7pt,fill=white,fill opacity=0.8,text opacity=1,font=\fontsize{6.5}{6.5}\selectfont] at (i.south east){#2};\end{tikzpicture}}%
\begin{tabular}{@{}c@{\hspace{2.5pt}}cccc@{}}
& & \footnotesize\strut \blast{} & \footnotesize\strut Ours: fusion & \footnotesize\strut Ours: fusion, ground-truth poses \\[1pt]
 & \dlab{0.7500\dpw}{side view} & \includegraphics[width=\dpw]{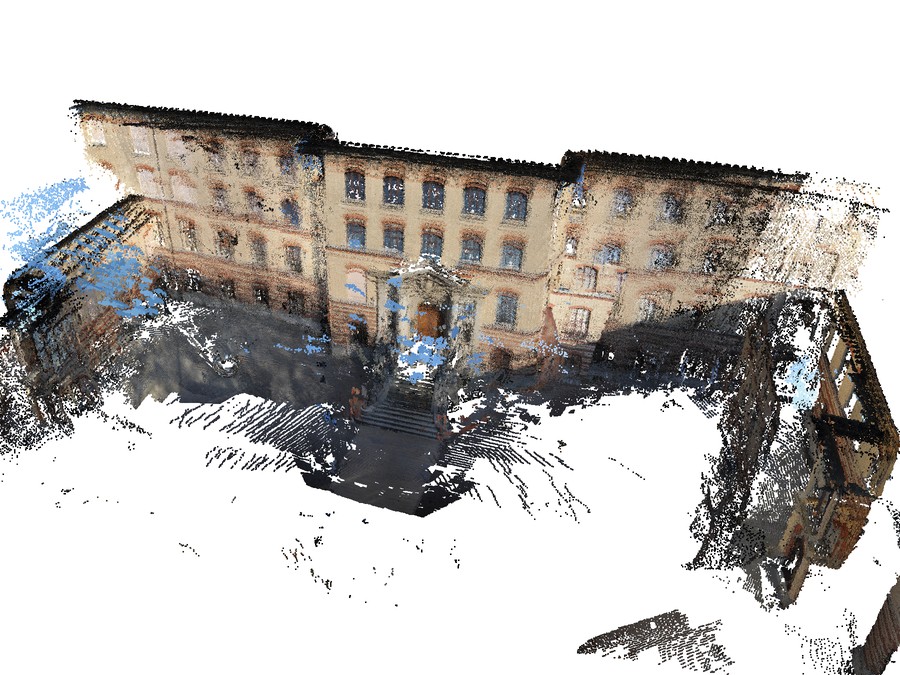} & \includegraphics[width=\dpw]{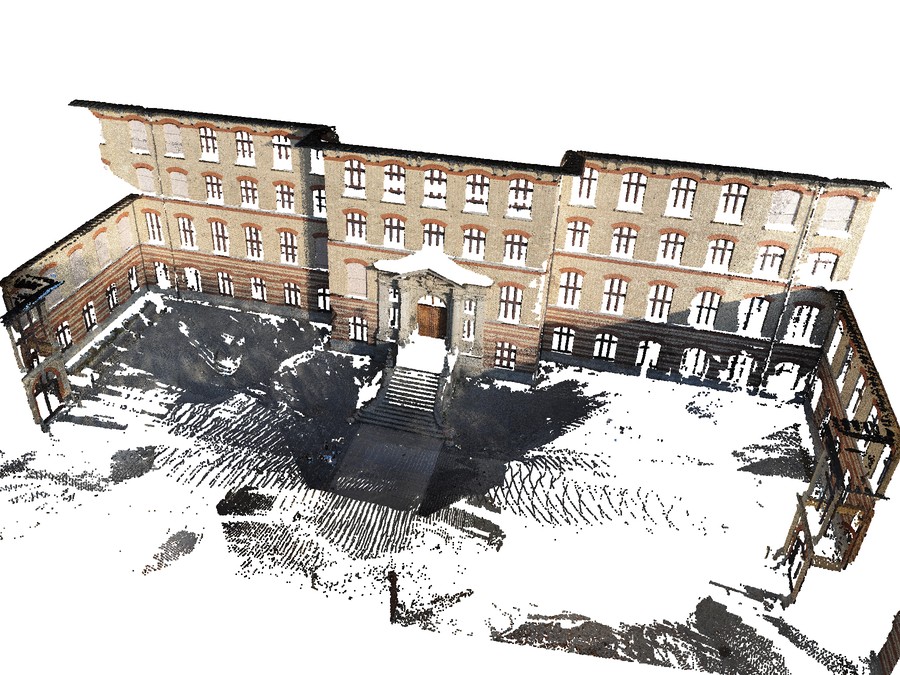} & \includegraphics[width=\dpw]{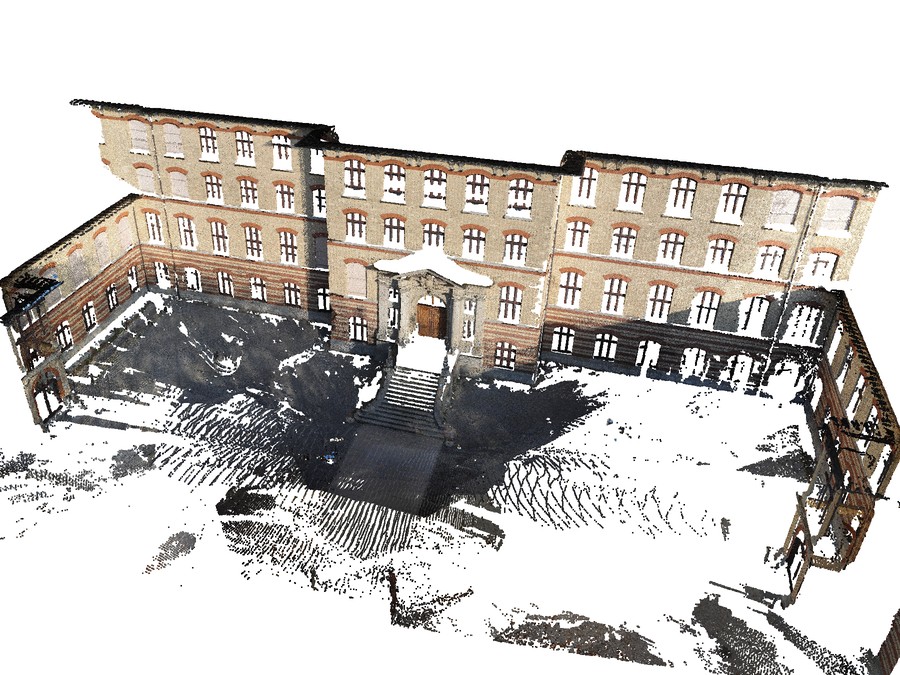} \\[1pt]
 & \dlab{0.7500\dpw}{distance} & \dtag{\includegraphics[width=\dpw]{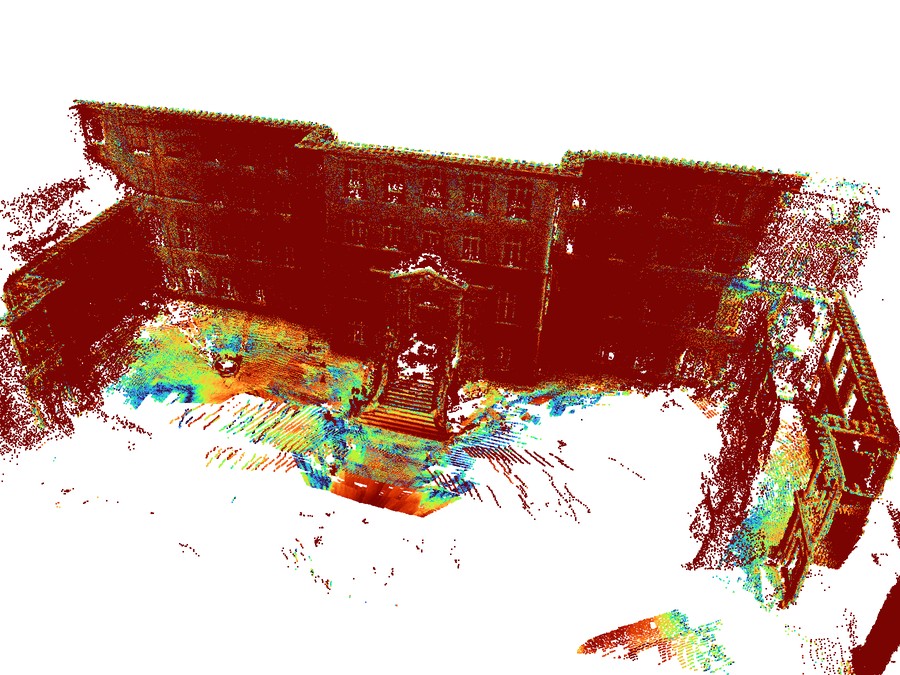}}{12.61\,cm} & \dtag{\includegraphics[width=\dpw]{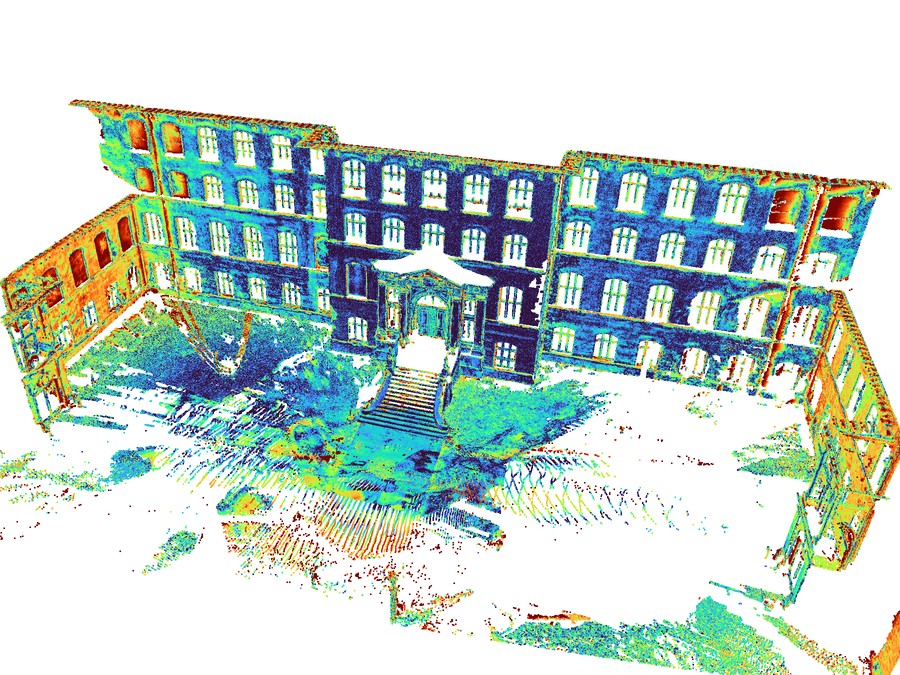}}{0.79\,cm} & \dtag{\includegraphics[width=\dpw]{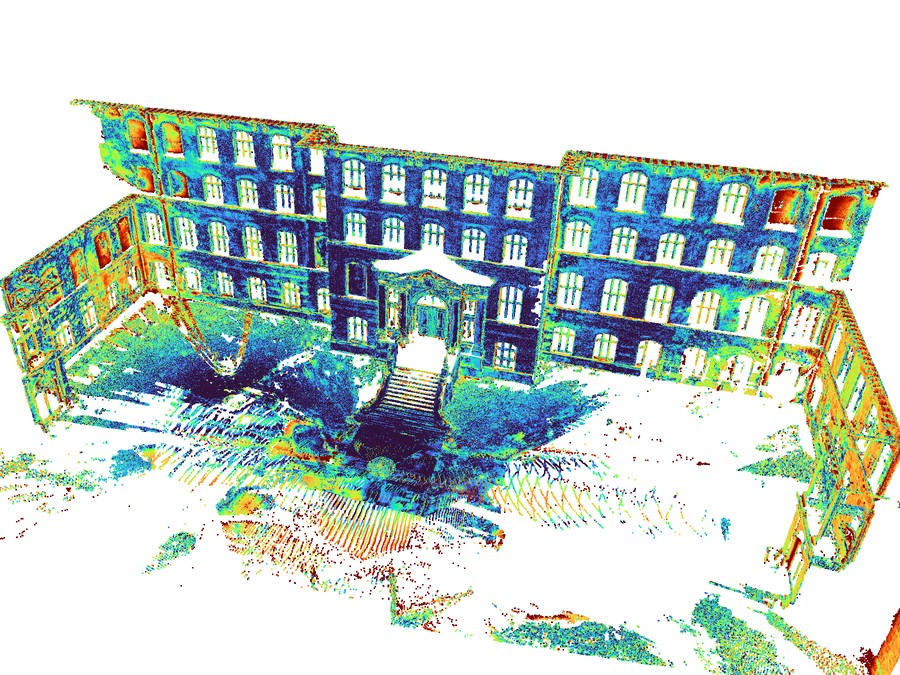}}{0.70\,cm} \\[1pt]
\smash{\rotatebox{90}{\makebox[\dimexpr2.0200\dpw+2pt\relax][c]{\footnotesize facade}}} & \dlab{0.5200\dpw}{slice} & \includegraphics[width=\dpw]{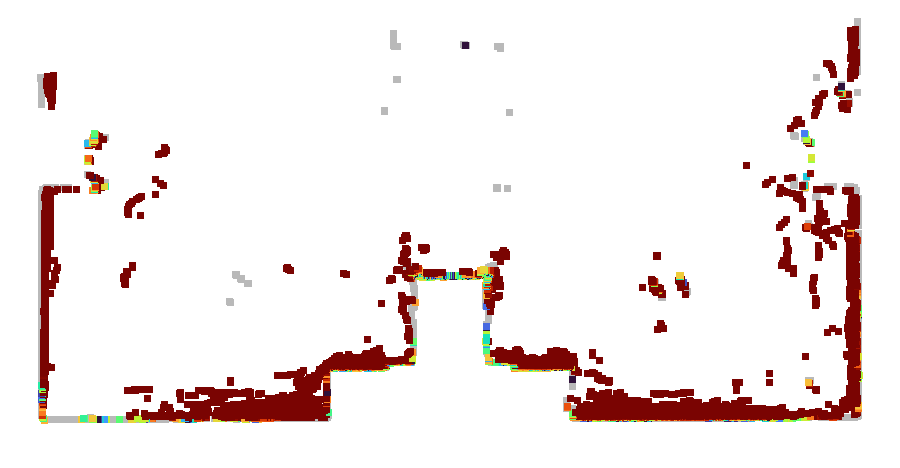} & \includegraphics[width=\dpw]{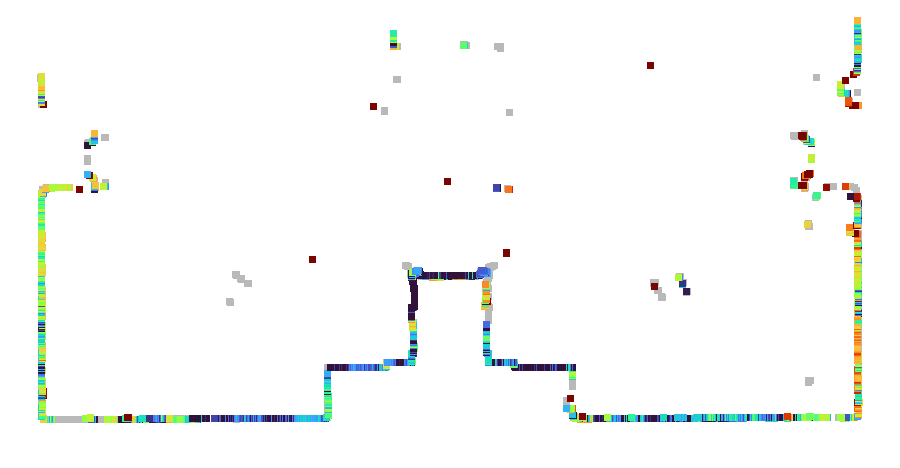} & \includegraphics[width=\dpw]{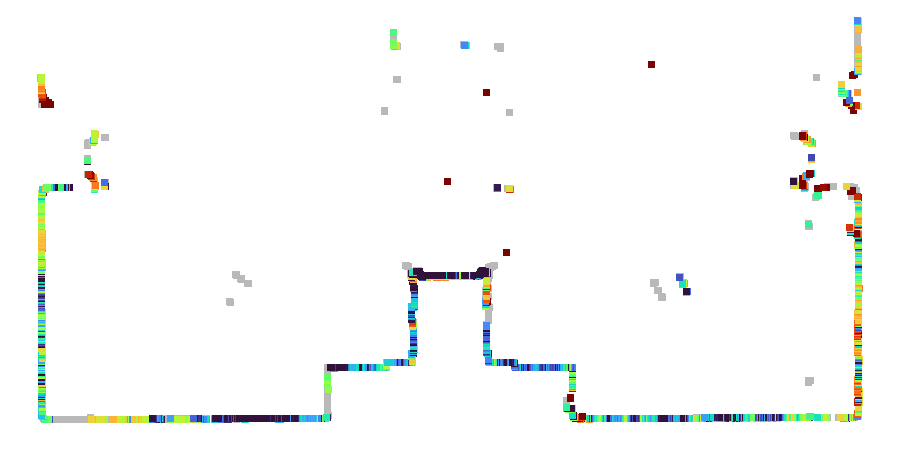} \\
\end{tabular}}\\[3pt]
\includegraphics[width=0.4\linewidth]{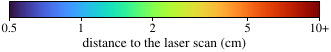}

%% file: sec/appendix_ablation.tex
\section{Component swap ablation}
\label{sec:supp-cross}

\input{tab/ablation}

\Cref{tab:cross} crosses our matches and dense BA with \blast{}'s on all 25 ETH3D scenes, both BAs starting from the same \vggto{} cameras.
Replacing either component improves over \blast{} alone; both together are fastest and most accurate.
Our dense BA does not rely on heuristic filtering of matches: the matching confidence and the robust loss suffice.

%% file: tab/ablation.tex
\begin{table}[t]
\caption{\textbf{Component swap: matches $\times$ BA backend} on ETH3D (25 scenes).
Both BAs start from the same \vggto{} cameras. AUC@$1^\circ$ and mean time per scene (s).
Replacing either our matcher or our BA improves over \blast{} alone; both together are the fastest and the most accurate.}
\label{tab:cross}
\centering\small
\setlength{\tabcolsep}{5pt}
\begin{tabular}{@{}lrrcrr@{}}
\toprule
& \multicolumn{2}{c}{\blast{} BA} && \multicolumn{2}{c}{Dense BA (ours)} \\
\cmidrule{2-3}\cmidrule{5-6}
Matches & AUC@$1^\circ$ & Time && AUC@$1^\circ$ & Time \\
\midrule
\blast{}                & 55.31 & 24.1 && 74.89 & 18.7 \\
Ours                    & \textbf{82.87} & \textbf{13.9} && \textbf{88.64} & \textbf{8.6} \\
\bottomrule
\end{tabular}
\end{table}

%% file: sec/appendix_context.tex
\section{Multiview context: examples and other methods}
\label{sec:supp-context}

\begin{figure}[t]
  \centering
  \includegraphics[width=\linewidth]{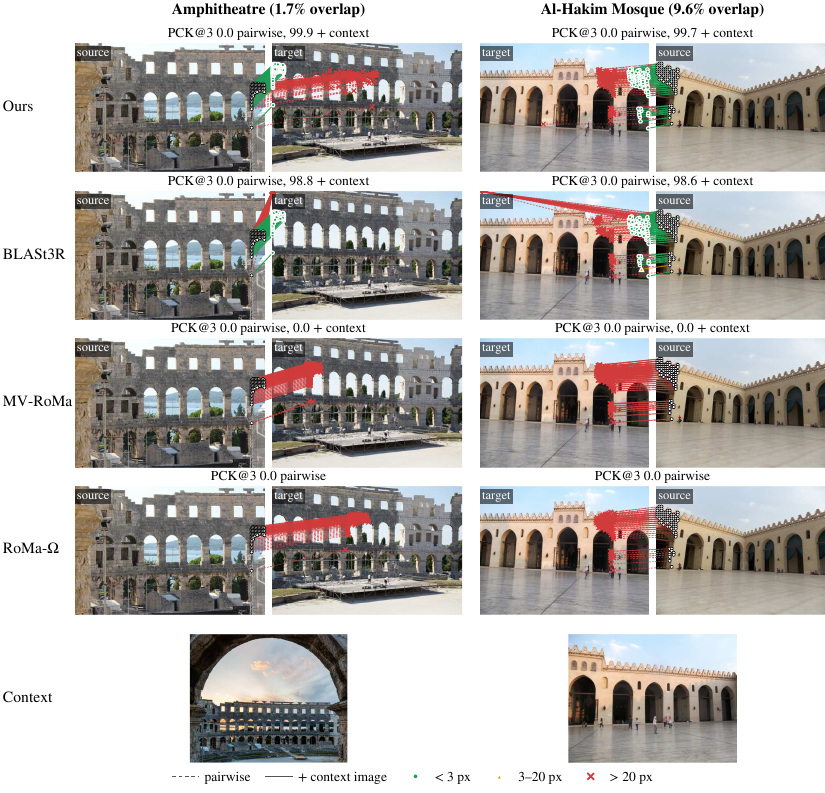}
  \caption{\textbf{Two low-overlap pairs, matched by every method.}
    Left: the pair of \cref{fig:supp-bridge}; right: a source and a target image of the Al-Hakim Mosque (MegaDepth-X), drawn with the target on the left so that the lines stay between the images.
    Lines join a regular grid of source pixels to each method's final matches in the target, coloured by the error against the ground truth; only pixels with ground truth are drawn.
    Dashed: the pair alone; solid: with the context image (bottom row).
    Numbers give refined PCK@3; MV-RoMa runs at its high-resolution setting ($672 \to 1344$), and \blast{} queries without a valid flow count as wrong.
    Only ours and \blast{} recover the pairs, and only with the context image; ours places the matches more precisely (PCK@1 $95.9$ and $85.3$ against $36.5$ and $60.3$).}
  \label{fig:supp-methods}
\end{figure}

\begin{figure}[t]
  \centering
  \includegraphics[width=\linewidth]{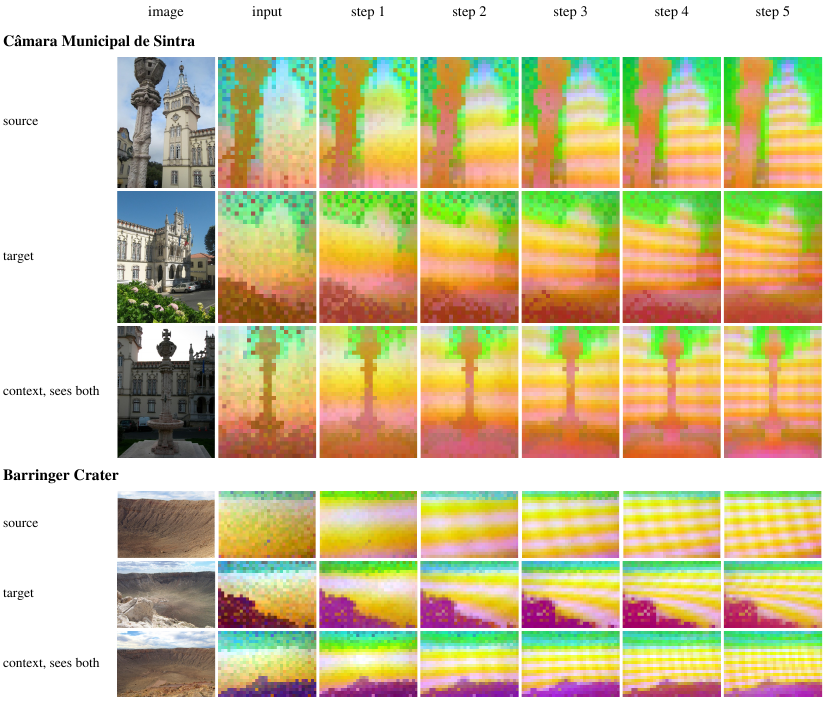}
  \caption{\textbf{The adapter stream across the loop steps.}
    Two MegaDepth-X scenes, forward pass over all 24 views: a source, a target and a context image that sees both.
    Each token is coloured by its projection on the first three principal components of the stream after the last step (all 24 views), with every step centred on its own mean and scaled to its own $1$--$99\%$ range.
    The final representation builds up over the steps, and periodic stripes emerge from step 2 on.}
  \label{fig:supp-pca}
\end{figure}

\paragraph{Example pairs.}
\Cref{fig:supp-methods} shows how the other methods match the pair of \cref{fig:supp-bridge} and a second low-overlap pair; both pairs are hand-picked illustrations.
No pairwise method recovers the first two pairs.
With the same context image, \blast{} also recovers them ($98.8$ and $98.6$ PCK@3), but its matches are less precise: PCK@1 is $36.5$ and $60.3$, against $95.9$ and $85.3$ for ours.
MV-RoMa does not recover them.
With all 24 views, the effect of context is not monotone for ours ($54.3$ and $0.4$), while \blast{} keeps $98.1$ and $90.7$.
On the C\^amara Municipal de Sintra pair of \cref{fig:supp-pca}, MV-RoMa succeeds pairwise ($74.1$ PCK@3) where ours fails ($1.9$); ours needs the context image ($93.5$).

\begin{figure}[t]
  \centering
  \begin{minipage}[t]{0.49\linewidth}
    \centering
    \includegraphics[width=\linewidth]{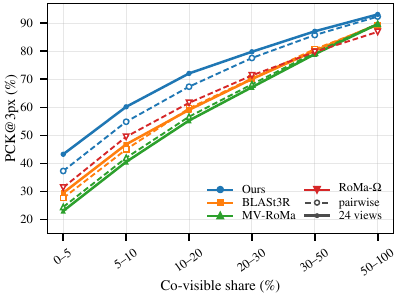}\\[-1pt]
    {\small (a) PCK@3px by overlap}
  \end{minipage}\hfill
  \begin{minipage}[t]{0.49\linewidth}
    \centering
    \includegraphics[width=\linewidth]{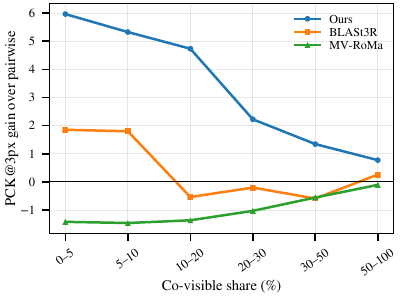}\\[-1pt]
    {\small (b) Gain of 24 views over pairwise}
  \end{minipage}
  \caption{\textbf{Every method on MegaDepth-X by overlap.}
    Refined (final) PCK@3px at $518^2$ on the 21{,}230 test pairs and overlap bins of \cref{fig:mdx-context}; settings as in \cref{tab:supp-mdx-methods}.
    (a) Dashed, hollow markers: pairwise; solid, filled markers: all 24 views.
    (b) Difference of the per-bin means.
    Only ours turns context into a consistent gain, largest where the pair alone has the least overlap.}
  \label{fig:supp-mdx-overlap}
\end{figure}

\paragraph{All test pairs.}
\Cref{tab:supp-mdx-methods} compares the methods on all 21{,}230 test pairs that every context size scored.
Only ours improves consistently with context, from $77.9$ to $80.3$ with 24 views and from $37.3$ to $43.3$ on pairs with less than $5\%$ overlap.
\blast{} stays between $71.8$ and $72.5$ PCK@3 for every context size, and MV-RoMa drops slightly, from $71.1$ to $70.4$.
\Cref{fig:supp-mdx-overlap} breaks this down by overlap, with the bins and pairs of \cref{fig:mdx-context}.
With 24 views, ours gains $6.0$ PCK@3 below $5\%$ overlap and $0.8$ above $50\%$; \blast{} gains $1.9$ and $1.8$ in the two bins below $10\%$ and changes by less than $0.6$ elsewhere, and MV-RoMa loses in every bin, by $1.0$ to $1.5$ below $30\%$.

\paragraph{Representation.}
\Cref{fig:supp-pca} shows the representation that the loop transformer builds over its steps.
We fit the first three principal components to the adapter stream after the last step, over all tokens of the 24 views, and project the stream of every step onto them, after centring each step on its own mean.
This basis captures $2.7\%$ of the variance at the input and $30$--$32\%$ at the last step, so the early columns show how much of the final representation is already present.
From step 2 on, periodic stripes appear and sharpen until step 5.
They do not simply follow the image rows: on the Barringer Crater target they tilt with the crater floor.

\input{tab/supp_mdx_context_methods}  %

%% file: tab/supp_mdx_context_methods.tex
\begin{table}[t]
  \caption{\textbf{Matching with multiview context on MegaDepth-X.}
    PCK in \% at 1, 3 and 5\,px ($518^2$), over the 21{,}230 ordered test pairs that every context size of every method scored (the pairs of \cref{fig:mdx-context}).
    Each method's final output: \romao{} with its refiner, MV-RoMa at $560^2$ without its high-resolution stage (which runs out of memory with 24 views), \blast{} with its own flow (queries without a valid flow count as wrong), and ours with the \romao{} refiner.
    Context: the pair alone, random groups of 4, 8 or 12 views that contain the pair, or all 24 views of the scene.
    The last column is PCK@3 on the pairs with less than $5\%$ overlap.}
  \label{tab:supp-mdx-methods}
  \centering\small
  \begin{tabular}{llrrrr}
    \toprule
    Method & Context & PCK@1 & PCK@3 & PCK@5 & PCK@3, ${<}5\%$ \\
    \midrule
    \romao{} & 2 views & 45.9 & 72.2 & 78.9 & 31.4 \\
    \midrule
    MV-RoMa & 2 views & 46.5 & 71.1 & 76.3 & 24.4 \\
     & 4 views & 46.2 & 70.4 & 75.4 & 22.9 \\
     & 8 views & 46.1 & 70.1 & 75.1 & 22.4 \\
     & 12 views & 46.2 & 70.2 & 75.3 & 22.7 \\
     & 24 views & 46.3 & 70.4 & 75.5 & 23.0 \\
    \midrule
    \blast{} & 2 views & 45.8 & 72.3 & 77.2 & 27.6 \\
     & 4 views & 45.5 & 71.8 & 76.6 & 27.2 \\
     & 8 views & 45.5 & 71.8 & 76.4 & 26.6 \\
     & 12 views & 45.6 & 72.0 & 76.7 & 28.2 \\
     & 24 views & 45.8 & 72.5 & 77.2 & 29.5 \\
    \midrule
    \method{} & 2 views & 51.0 & 77.9 & 84.1 & 37.3 \\
     & 4 views & 51.0 & 78.3 & 84.8 & 38.9 \\
     & 8 views & 51.4 & 79.3 & 85.9 & 40.8 \\
     & 12 views & 51.5 & 79.6 & 86.3 & 42.1 \\
     & 24 views & 51.8 & 80.3 & 87.1 & 43.3 \\
    \bottomrule
  \end{tabular}
\end{table}

%% file: sec/appendix_gpuba.tex
\clearpage  %
\section{GPU bundle adjustment comparison}
\label{sec:supp-gpuba}

We run existing GPU bundle adjustments on the same input considered for our approach (\cref{tab:supp-gpuba}).
General-purpose solvers are not suitable: MegBA~\citep{ren2022megba} (in single-GPU mode) is 15--27$\times$ slower and BAE~\citep{zhan2026bae} 59$\times$ slower, and both use far more memory.

DROID-SLAM's BA~\citep{teed2021droid} also exploits the regular structure of dense depth, but not the regular view graph.
It loops over an irregular list of unordered image pairs, caching per-pair blocks with further passes gathering them.
We iterate over a star-wise loop, processing each image with all its targets in one pass with regular memory access, and computing Jacobians on the fly.
Ours is 3.0$\times$ faster on ETH3D and 8.6$\times$ on TUM, using less memory.
DroidCalib~\citep{hagemann2023droidcalib} adds self-calibration but is 16--88$\times$ slower.

\paragraph{Comparison to DROID-style dense BA.}
DROID-SLAM’s BA is designed to be integrated with a neural network that is trained end-to-end to predict per-pixel weights to down-weight outliers and to control the damping of depth updates. The BA itself supports only an L2 loss and fixed-damping Gauss–Newton, with no robust loss or adaptive Levenberg–Marquardt damping. We disable its update network and instead run it for 20 iterations using our dense matches, confidence, and \vggto{} initialization. For fairness, we disable the depth prior in our approach and minimize the same objective. We report results on TUM, using fixed ground truth intrinsics. We also report results in an uncalibrated mode, in which intrinsics are free. We then compare against DroidCalib, which extends DROID-SLAM with self-calibration.
The results are given in \cref{tab:supp-droid}. Our approach, when using the same L2 loss, is both faster and more accurate, in both calibration modes. With only fixed-damping Gauss–Newton, DROID-SLAM ends at a 4.4\,\% higher cost after 20 iterations (median over 9 sequences). Using the Cauchy loss reduces the influence of outliers and further improves accuracy.

\begin{table}[ht]
\caption{\textbf{Our BA against the BA of DROID-SLAM and DroidCalib} on TUM RGB-D fr1 (9 sequences), with the same dense matches and initialization, 20 iterations, one RTX~5090.}
\label{tab:supp-droid}
\centering\small
\setlength{\tabcolsep}{5pt}
\begin{tabular}{@{}llrr@{}}
\toprule
Solver & Loss & ATE (cm) $\downarrow$ & ms / iteration $\downarrow$ \\
\midrule
\multicolumn{4}{@{}l}{\textit{Calibrated (fixed intrinsics)}} \\
\method{} & L2 & 4.8 & 11.5 \\
DROID-SLAM & L2 & 8.0 & 100 \\
\method{} & Cauchy & 2.3 & 11.6 \\
\midrule
\multicolumn{4}{@{}l}{\textit{Uncalibrated (free intrinsics)}} \\
\method{} & L2 & 3.4 & 13.4 \\
DroidCalib & L2 & 5.2 & 1{,}235 \\
\method{} & Cauchy & 2.2 & 14.1 \\
\bottomrule
\end{tabular}
\end{table}
\FloatBarrier

%% file: sec/appendix_depth.tex
\section{Per-pixel depth evaluation}
\label{sec:supp-depth}

We evaluate the per-pixel depth on the official ScanNet++~\citep{yeshwanth2023scannetpp} validation split, which includes 50 scenes. We follow a protocol similar to DVLT~\citep{burzio2026dejaview}, with 100 frames per scene at a uniform stride. They are all unseen in our training, as we perform our own train/validation split only inside the official training split. We also evaluate using the 13 ETH3D scenes with laser-scan ground truth (all images). Both are evaluated without known poses. We report the standard metrics AbsRel and the inlier ratios $\delta{<}1.03$ and $\delta{<}1.25$ (\cref{tab:supp-depth}). The gain is more visible at the tight threshold, while $\delta{<}1.25$ is saturated for all three methods.

We align predicted depth to ground truth using the median of per-pixel ratios, with either one scale per scene or one scale per image. The depth of VGGT-$\Omega$ has inconsistent scale across views: switching from per-scene to per-image alignment lowers its AbsRel substantially. After BA, the scale across views is largely consistent and the two alignments give similar results.

With per-scene alignment, BA improves depth significantly by jointly aligning inter-view scale. With per-image alignment, which isolates improvement beyond scale consistency, BA still lowers AbsRel, by half on ETH3D and modestly on ScanNet++. Fusion further improves depth in both cases by aggregating cross-view consensus weighted by uncertainty.
\FloatBarrier

%% file: sec/appendix_fastmap.tex
\section{Comparison with FastMap on large-scale scenes}
\label{sec:supp-fastmap}

We compare to FastMap~\citep{li2026fastmap} on the Eyeful Tower dataset~\citep{xu2023vrnerf}, using two of the largest scenes that its evaluation already considers, apartment and kitchen with about 3.8k and 6.0k images. FastMap’s own runtime protocol excludes matching time because it starts from a COLMAP database obtained with exhaustive matching. We additionally report the matching time and the runtime of the final optimization step (their epipolar refinement vs.\ our dense BA) separately (\cref{tab:supp-fastmap}), for a more direct comparison. We measure FastMap on the same RTX~5090 GPU as ours, yielding faster times than reported in their paper on an A6000.
The most comparable part is the final optimization step. FastMap’s epipolar refinement uses first-order optimization (Adam) and takes more than 10k iterations, while our 20 Levenberg–Marquardt iterations take less wall time. End to end, FastMap’s AUC@$1^\circ$ is an order of magnitude lower. Its own paper also reports it much faster than COLMAP/GLOMAP, but with lower AUC@$1^\circ$ on these scenes.

\begin{table}[ht]
\caption{\textbf{Eyeful Tower, one RTX~5090.}
FastMap protocol: runtime excluding matching, following FastMap.
Optimization: our dense BA with its setup / the epipolar refinement of FastMap.
We timed FastMap on the same GPU (its paper reports 549 / 2{,}202\,s). The AUC of FastMap, and the FastMap protocol time and AUC of $^a$, are from FastMap's paper, with its hardware (one GPU and a 24-core / 48-thread CPU for COLMAP~\citep{schonberger2016structure} and GLOMAP~\citep{pan2024glomap}).}
\label{tab:supp-fastmap}
\centering\small
\setlength{\tabcolsep}{3pt}
\begin{tabular}{@{}lrrrrrr@{}}
\toprule
& \multicolumn{4}{c}{Runtime} & \multicolumn{2}{c}{AUC $\uparrow$} \\
\cmidrule(lr){2-5}\cmidrule(l){6-7}
Method & Matching & FastMap protocol & Optimization (steps) & Total & @$1^\circ$ & @$3^\circ$ \\
\midrule
\multicolumn{7}{@{}l}{\textit{apartment, 3.8k images}} \\
\textbf{\method{}} & \textbf{728\,s} & \textbf{37\,s} & \textbf{20\,s} (20 LM) & \textbf{765\,s} & \textbf{70.2} & \textbf{86.1} \\
FastMap & ${\sim}$7.3\,h & 442\,s & 58\,s (12.6k Adam) & ${\sim}$7.4\,h & 6.4 & 45.5 \\
COLMAP / GLOMAP$^a$ & ${\sim}$7.3\,h & 51.5\,h / 1.6\,h & -- & -- & 21.9 / 18.2 & 62.0 / 50.5 \\
\midrule
\multicolumn{7}{@{}l}{\textit{kitchen, 6.0k images}} \\
\textbf{\method{}} & \textbf{1{,}117\,s} & \textbf{50\,s} & \textbf{27\,s} (20 LM) & \textbf{1{,}167\,s} & \textbf{85.9} & \textbf{95.2} \\
FastMap & ${\sim}$38\,h & 1{,}137\,s & 55\,s (11.0k Adam) & ${\sim}$38\,h & 4.6 & 38.1 \\
COLMAP / GLOMAP$^a$ & ${\sim}$38\,h & timed out / 6.4\,h & -- & -- & -- / 14.4 & -- / 41.2 \\
\bottomrule
\end{tabular}
\end{table}
\FloatBarrier

%% file: sec/appendix_scaling.tex
\section{Scaling with the number of views}
\label{sec:supp-scaling}

\begin{figure}[ht]
\centering
\begin{minipage}{0.48\linewidth}
  \centering
  \includegraphics[width=\linewidth]{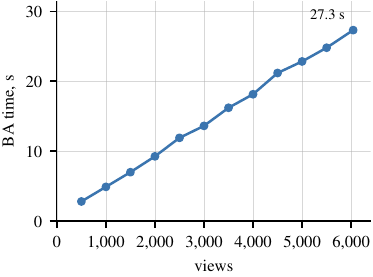}
\end{minipage}\hfill
\begin{minipage}{0.48\linewidth}
  \centering
  \includegraphics[width=\linewidth]{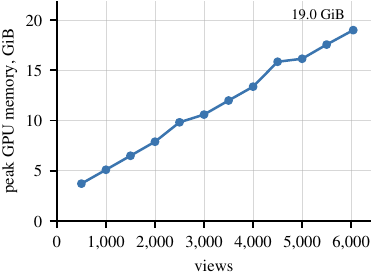}
\end{minipage}
\caption{\textbf{BA runtime and memory against the number of views}, subsets of the Eyeful Tower kitchen, one RTX~5090.
Left: BA time, 20 iterations including setup. Right: peak GPU memory over the same steps (allocated memory plus the CUDA context, excluding PyTorch's cache).}
\label{fig:supp-scaling}
\end{figure}

We measure our BA on subsets of the Eyeful Tower kitchen (\cref{sec:supp-fastmap}) from 500 to 6{,}042 views (\cref{fig:supp-scaling}).
Runtime and peak GPU memory grow about linearly with the number of views, to 27.3\,s and 19.0\,GiB at 6{,}042 views.

\FloatBarrier

%% file: sec/appendix_config.tex
\section{Experiment configurations}
\label{sec:supp-config}

Image sizes follow \vggto{}: each image is resized, keeping its aspect ratio, to about 1{,}024 patches of $16{\times}16$ pixels, about $512^2$ pixels in total (\cref{tab:supp-config}).
All main experiments share the BA settings: a Cauchy loss with a scale of 2 pixels, a log-depth prior with strength $\lambda_{\mathrm{p}}=1$ (\cref{sec:dba}), and at most 20 Levenberg--Marquardt iterations.
As shown in \cref{fig:overview}, for pose estimation, BA uses the refined matches sampled on the coarse matching grid, which is stride 4 of the feedforward input image resolution for all settings including HR. For additional dense reconstruction, we include all refined matches at the resolution of the refinement input for a fixed-pose BA. Specifically, dense reconstruction on ETH3D uses the HR config, with $832{\times}1248$ depth resolution, while for ScanNet++ without additional high-resolution refinement, the depth resolution is the same as the feedforward input resolution $416{\times}624$.
For long videos, we follow \blast{} and only take stride 4 frames as input and interpolate other frames for pose evaluation. We use a uniform stride to get 30 keyframes and do edge selection shown in \cref{sec:dba} (Edge selection): keyframes match each other, and the other frames get the 8 nearest keyframes plus their temporal neighbours. Then we chunk the frames into continuous windows with a 5-frame overlap and include the keyframes to form windows of around 100 frames, to cover all the edges selected. Each window is aligned to the first by a $\mathrm{Sim}(3)$ on the shared frames, and then one global BA refines all frames.
\begin{table}[ht]
\caption{\textbf{Configuration of the main experiments.} Image sizes follow \vggto{}.}
\label{tab:supp-config}
\centering\small
\setlength{\tabcolsep}{5pt}
\begin{tabular}{@{}llll@{}}
\toprule
Experiment & Image resolution & High-res refinement & Shutter \\
\midrule
ETH3D (\cref{tab:eth3d}) & $416{\times}624$ & no & global \\
ETH3D HR (\cref{tab:eth3d}) & $416{\times}624$ & $832{\times}1248$ & global \\
Texture-Poor (\cref{tab:texturepoor}) & $512{\times}512$ & no & global \\
TUM RGB-D (\cref{tab:tum}) & $448{\times}592$ & no & global \\
TUM RGB-D, rolling-shutter rows (\cref{tab:tum}) & $448{\times}592$ & no & rolling \\
ETH3D-SLAM (\cref{tab:eth3dslam}) & $400{\times}656$ & no & global \\
ScanNet++ depth (\cref{tab:supp-depth}) & $416{\times}624$ & no & global \\
ETH3D depth (\cref{tab:supp-depth}) & $416{\times}624$ & $832{\times}1248$ & global \\
\bottomrule
\end{tabular}
\end{table}
\FloatBarrier